\ifdefined\pdfminorversion\pdfminorversion=7\fi
\PassOptionsToPackage{no-math}{fontspec}
\AddToHook{package/libertine/after}{\ifXeTeX
  \defaultfontfeatures[inconsolata]{Extension=.otf,
    UprightFont=Inconsolatazi4-Regular,BoldFont=Inconsolatazi4-Bold}
\fi}
\documentclass[sigconf,nonacm,11pt]{acmart}
\usepackage{amsmath,booktabs,array,tabularx,multirow,makecell}
\usepackage{needspace}
\usepackage{longtable}
\usepackage{placeins,microtype}
\usepackage{balance}
\usepackage{float}
\usepackage{enumitem}
\usepackage[scaled=1.1]{zlmtt}
\AtBeginDocument{%
  \let\ReportOriginalNormalsize\normalsize
  \renewcommand{\normalsize}{%
    \ReportOriginalNormalsize
    \fontsize{11}{13.6}\selectfont
    \setlength{\normalbaselineskip}{13.6pt}%
  }%
  \normalsize
}
\normalsize
\setcopyright{none}
\acmConference{}{}{}
\acmBooktitle{}
\acmDOI{}
\acmISBN{}
\setcitestyle{authoryear,sort&compress,round,semicolon,aysep={,},yysep={,}}
\let\cite\citep
\makeatletter
\AddToHook{env/thebibliography/before}{%
  \let\@biblabel\NAT@biblabelnum
  \let\@bibsetup\NAT@bibsetnum
}
\makeatother

\newcommand{\namedref}[3][]{%
  \leavevmode\begingroup
  \hypersetup{pdfborder={0 0 1},pdfborderstyle={/S/U/W 0.5},linkbordercolor=ReportLink}%
  \hyperref[#3]{#2~\ref*{#3}#1}%
  \endgroup
}
\newcommand{\secref}[1]{\namedref{Section}{#1}}
\newcommand{\figref}[1]{\namedref{Figure}{#1}}
\newcommand{\tabref}[1]{\namedref{Table}{#1}}
\newcommand{\appref}[1]{\namedref{Appendix}{#1}}

\newcommand{\ReportTitle}{Shield-Jev 1.0: A Calibrated Enterprise Risk Decision Model}
\newcommand{\ReportSubtitle}{}
\newcommand{\ReportShortTitle}{Shield-Jev 1.0 Technical Report}
\newcommand{\ReportDate}{\the\year-\ifnum\month<10 0\fi\the\month-\ifnum\day<10 0\fi\the\day}
\title{\ReportTitle}
\subtitle{\ReportSubtitle}
\renewcommand{\shortauthors}{Zhang et al.}
\newcommand{\ReportAuthorLine}{%
  Kangzhi Zhang\textsuperscript{1,2\textdagger},
  Suyang Zhong\textsuperscript{1,4\textdagger},
  Jingzhe Zhu\textsuperscript{1\textdagger},
  Liyao Sun\textsuperscript{1},
  Daoyuan Lin\textsuperscript{1},
  Jing Wang\textsuperscript{1},
  Zilin Wang\textsuperscript{1,5},
  Zeqi Ren\textsuperscript{1,3},
  Tian Gan\textsuperscript{1},
  Qingqing Sun\textsuperscript{1*},
  Shuai Chen\textsuperscript{1*},
  Tianyi Zhang\textsuperscript{1*}}
\newcommand{\ReportInstitutionLine}{%
  \textsuperscript{1}Ant International\quad
  \textsuperscript{2}Nanjing University\quad
  \textsuperscript{3}Fudan University\\
  \textsuperscript{4}Xiamen University\quad
  \mbox{\textsuperscript{5}Hong Kong University of Science and Technology (GZ)}}
\newcommand{\ReportContributionLine}{%
  \textsuperscript{\textdagger}\,These authors contributed equally to this work.
  \quad
  \textsuperscript{*}\,Corresponding authors.
}
\date{}
\ifXeTeX\AtBeginDvi{}\fi
\usepackage{colortbl}
\usepackage{tcolorbox}
\tcbuselibrary{raster,skins}
\usepackage{tikz}
\definecolor{ReportAbstractBackground}{HTML}{F2F8FD}
\definecolor{ReportLink}{HTML}{1677FF}
\definecolor{ReportSection}{HTML}{103CC8} 
\definecolor{ReportInk}{HTML}{252A30}
\definecolor{ReportMuted}{HTML}{707070}
\definecolor{ReportRule}{HTML}{BDBDBD}
\definecolor{ReportAccent}{HTML}{765B91}
\makeatletter
\def\@titlefont{\fontsize{17}{21}\selectfont\rmfamily\bfseries\color{ReportInk}}
\def\@subtitlefont{\fontsize{10}{12}\selectfont\rmfamily\mdseries\color{ReportMuted}}

\let\ReportOriginalMkteasers\@mkteasers
\def\@mkteasers{%
  \ReportOriginalMkteasers
  \global\setbox\mktitle@bx=\vbox{%
    \unvbox\mktitle@bx
    \hsize=\textwidth\linewidth=\textwidth\columnwidth=\textwidth
    \normalfont\normalsize\parindent=0pt
    \vskip8pt
    \begin{tcolorbox}[colback=ReportAbstractBackground,
      colframe=ReportAbstractBackground,boxrule=0.5mm,arc=2mm,
      left=5mm,right=5mm,top=5mm,bottom=5mm,width=\textwidth]
      {\normalfont\fontsize{12}{16}\selectfont
 \bfseries\color{ReportSection}\abstractname\par}\vskip5pt
      {\normalfont\fontsize{10}{12}\selectfont\color{black}%
        \setlength{\parindent}{0pt}\ignorespaces\@abstract\par}
    \end{tcolorbox}
    \vskip10pt
  }%
}
\let\@mkabstract\relax

\AtBeginDocument{%
  \setlength{\headheight}{28pt}\addtolength{\topmargin}{-16pt}%
  \fancypagestyle{standardpagestyle}{%
    \fancyhf{}%
    \fancyhead[L]{\sffamily\bfseries\fontsize{7.5}{9}\selectfont ANT INTERNATIONAL}%
    \fancyhead[R]{\sffamily\fontsize{7.5}{9}\selectfont\color{ReportMuted}\ReportShortTitle}%
    \fancyfoot[C]{\normalfont\footnotesize\thepage}%
  }%
  \fancypagestyle{firstpagestyle}{%
    \fancyhf{}%
    \fancyhead[L]{\raisebox{20pt}[0pt][0pt]{\includegraphics[width=123pt]{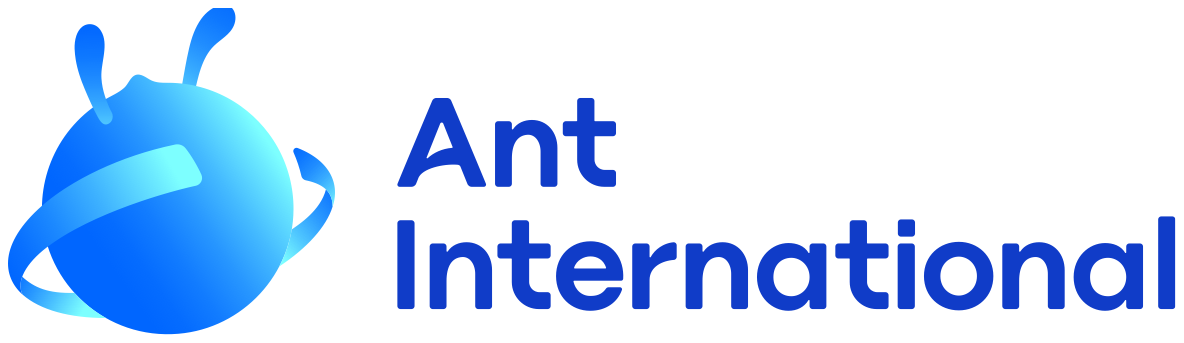}}}%
    \fancyhead[R]{\sffamily\fontsize{8}{10}\selectfont\color{ReportMuted}%
      \raisebox{26pt}[0pt][0pt]{\begin{tabular}{@{}r@{}}RESEARCH / TECHNICAL REPORT\\\ReportDate\end{tabular}}}%
    \fancyfoot[C]{\normalfont\footnotesize\thepage}%
  }%
  \pagestyle{standardpagestyle}\color{ReportInk}\raggedbottom
}
\makeatother
\AtEndPreamble{%
  \hypersetup{pdfauthor={},pdftitle={\ReportTitle},
  colorlinks=true,linkcolor=ReportLink,citecolor=ReportSection,urlcolor=ReportLink}%
}

\AtBeginDocument{%
  \onecolumn
  \setlength{\parindent}{0pt}%
  \setlength{\parskip}{0.5\baselineskip}%
}
\makeatletter
\renewcommand\section{\Needspace{5\baselineskip}\@startsection{section}{1}{0pt}%
  {2.2ex plus .4ex minus .2ex}{.8ex}%
  {\normalfont\fontsize{13}{14}\selectfont\bfseries\color{ReportSection}}}
\renewcommand\subsection{\Needspace{4\baselineskip}\@startsection{subsection}{2}{0pt}%
  {1.6ex plus .3ex minus .2ex}{.5ex}{\normalfont\normalsize\bfseries\color{ReportSection}}}
\renewcommand\subsubsection{\@startsection{subsubsection}{3}{0pt}%
  {2ex plus 2.5pt minus 1.5pt}{2pt}{\normalfont\normalsize\bfseries\itshape\color{ReportSection}}}
\newcommand\ReportParagraph{\@startsection{paragraph}{4}{0pt}%
  {1ex plus .2ex minus .2ex}{-.5em}{\normalfont\normalsize\bfseries\itshape}}
\RenewDocumentCommand{\paragraph}{s o m}{%
  \IfBooleanTF{#1}{\ReportParagraph*{#3\@addpunct{.}}}{%
    \IfNoValueTF{#2}{\ReportParagraph{#3\@addpunct{.}}}{%
      \ReportParagraph[#2]{#3\@addpunct{.}}}}%
}
\renewcommand\@seccntformat[1]{\csname the#1\endcsname.\hspace{.5em}}
\makeatother
\let\ReportOriginalRomanFamily\rmdefault
\let\ReportOriginalDefaultFamily\familydefault
\usepackage{XCharter}
\let\ReportAuthorFontFamily\rmdefault
\let\rmdefault\ReportOriginalRomanFamily
\let\familydefault\ReportOriginalDefaultFamily
\makeatletter
\def\@authorfont{\normalfont\fontfamily{\ReportAuthorFontFamily}\bfseries\fontsize{10}{13}\selectfont}
\def\@affiliationfont{\normalfont\fontfamily{\ReportAuthorFontFamily}\fontsize{9.5}{12.5}\selectfont}
\def\@mkauthors{%
  \global\setbox\mktitle@bx=\vbox{%
    \unvbox\mktitle@bx
    \hsize=\textwidth\linewidth=\textwidth
    \parindent=0pt\parskip=0pt\centering\vskip-22pt
    \vskip8pt
    {\@authorfont\ReportAuthorLine\par}%
    \vskip5pt
    {\@affiliationfont\ReportInstitutionLine\par}%
    \vskip4pt
    {\@affiliationfont\ReportContributionLine\par}%
    \vskip8pt
  }%
}
\let\ReportOriginalPrintTopMatter\@printtopmatter
\def\@printtopmatter{%
  \let\ReportSavedTwoColumn\twocolumn
  \def\twocolumn[##1]{##1\par}%
  \ReportOriginalPrintTopMatter
  \let\twocolumn\ReportSavedTwoColumn
}
\makeatother
\begin{document}
\begin{abstract}
Enterprise governance, risk management, and compliance (GRC) require fast, evidence-based decisions at scale. Decision models fit this setting well by scoring all candidate answers in one pass and returning probabilities directly. However, existing models usually focus on one area and assume every question has a single right answer in a fixed list. In practice, enterprise risk reviews cover many specialized domains, often require selecting multiple obligations at once, and need the model to abstain when no listed option applies or key evidence is missing. We introduce Shield-Jev 1.0, along with the Shield-Jev-Data corpus and the GRC-Decision-Index benchmark. To support all of these capabilities in one model, we propose Calibrated Multi-Task Decision Adaptation (\textsc{CMDA}), which keeps the base model fixed and trains lightweight adapters to produce calibrated probabilities while supporting single-pass multi-select scoring and reliable abstention. On GRC-Decision-Index, Shield-Jev-1.0-9B achieves 82.15\% macro accuracy and 0.0652 expected calibration error (ECE), outperforming all evaluated 9B and 27B open baselines on both metrics. Its ECE is 36.4\% lower than that of elephant-1. Shield-Jev-1.0-27B reaches 84.26\% macro accuracy and 0.0598 ECE. At both scales, single-pass multi-select scoring reduces the number of forward passes by a factor of 5.84 relative to per-option scoring. Both models more than halve the forced guessing rate when the correct option is absent and also reduce it when evidence is insufficient. Accuracy on the internal general suite and Public Skill on the Jev Decision Index stay within 0.15 points of the respective base model scores.
\end{abstract}

\maketitle
\normalsize
\setlength{\parskip}{0.5\baselineskip}

\section{Introduction}
Enterprise risk management relies on making fast, evidence-based decisions at scale~\cite{iso2018riskmanagement,iia2024globalstandards}, a setting where standard generative language models are often too slow. Decision models like Jev~\cite{almeida2026jev} avoid this bottleneck: instead of generating text, they score a list of candidate answers at once and return probabilities directly. However, general-purpose models lack the specialized knowledge needed for risk work. Most domain benchmarks cover one field, such as finance~\cite{wu2023bloomberggpt,xie2023pixiu,sugiura2026edinetbench,zhong2026finriskatlas} or AI regulation~\cite{marino2026airegbenchbenchmarkinglanguagemodels}, and recent multi-domain compliance datasets~\cite{kang2025guardsetx,hu2026omnicompliance} focus on LLM safety guardrails. Following standard domain adaptation~\cite{gururangan2020dontstop}, recent decision models likewise target single fields with separate setups~\cite{chen2026secjev,zhao2026cyberjev,ram2026radkev,li2026edujev,abouelhadid2026eojev}, leaving enterprise risk management without a unified way to train and evaluate models across domains.

Enterprise risk reviews require three capabilities beyond single-choice scoring.
\begin{itemize}[leftmargin=1.5em, itemsep=2pt, topsep=2pt]
    \item \textbf{Multi-select checklists.} A single risk check often tests a checklist of rules where several items apply at once~\cite{hendrycks2021cuad,bora2025aimscheck}. Scoring each item as a separate yes/no query multiplies inference cost by the checklist length.
    \item \textbf{Abstention on unanswerable cases.} In high-stakes risk decisions, when no listed option fits or the evidence is incomplete, the model should abstain~\cite{wen2025abstention,tam2025nota}.
    \item \textbf{Calibrated probabilities.} Risk systems use predicted probabilities directly to set alert thresholds~\cite{zhao2021calibrating}. Because companies run dozens of different checks, these probabilities must be calibrated without per-task tuning~\cite{guo2017calibration}, while staying reliable on general tasks.
\end{itemize}
\begin{figure}[t]
\centering
\includegraphics[width=\linewidth]{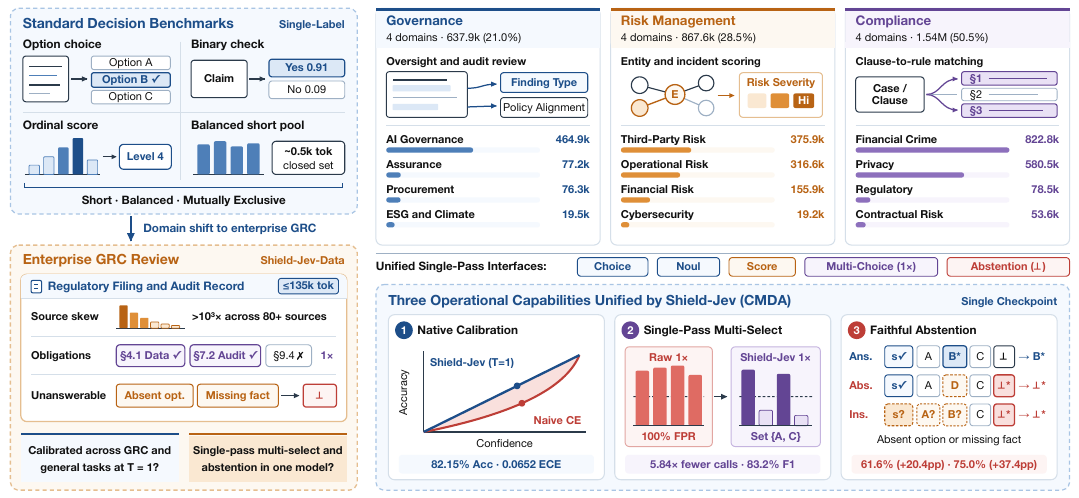}
\caption{Overview of Shield-Jev. The left illustrates the shift from single-choice tasks to GRC review. The upper right groups twelve domains by pillar. The lower right pairs schematic examples with 9B results for calibration, multi-select scoring, and abstention.}
\Description{Overview diagram contrasting standard single-label decision benchmarks with enterprise GRC challenges, twelve Shield-Jev-Data domains across three pillars, and three capabilities unified by CMDA.}\label{fig:riskjev-data-paradigm}
\end{figure}

We introduce Shield-Jev, an open framework for building and evaluating enterprise risk decision models (\figref{fig:riskjev-data-paradigm}). We organize our risk taxonomy around two industry standards: twelve areas under Governance, Risk Management, and Compliance (GRC)~\cite{racz2010frame,oceg_grc}, crossed with the six stages of the ISO~31000 risk-management process~\cite{iso2018riskmanagement}. 
Separating the \emph{risk domain} (e.g., privacy) from the \emph{risk-management stage} (e.g., risk identification) guides both corpus construction and evaluation across domains and workflow stages.
Under this taxonomy, we build the Shield-Jev-Data training corpus and the GRC-Decision-Index benchmark from public regulatory records and domain datasets (\secref{sec:data}, \figref{fig:domain-distribution}).
Beyond single-answer GRC tasks, we also create test suites for multi-select checklists and abstention under both missing options and missing evidence, and check in \appref{app:general-retention} that general accuracy and probability calibration hold across internal and public benchmarks~\cite{kotha2024understanding,luo2023empirical}.

To support all of these capabilities in a single model, we propose Calibrated Multi-Task Decision Adaptation (\textsc{CMDA}), illustrated in \figref{fig:riskjev-framework}. Instead of retraining the full base model, \textsc{CMDA} keeps it fixed and trains one lightweight shared adapter along with a monotonic multi-select readout. Using a single scoring interface, it jointly learns to keep probabilities calibrated across risk and general tasks, score multi-select checklists in one pass, and abstain when a question cannot be answered (\secref{sec:cmda}). Handling all twelve risk domains, general queries, and decision formats in one model removes the need to maintain separate models or route inputs between them, while keeping predicted probabilities comparable across tasks.

We train Shield-Jev-1.0-9B and Shield-Jev-1.0-27B with \textsc{CMDA}. Evaluated from a single checkpoint per scale across all suites, Shield-Jev delivers four main results:
\begin{itemize}[leftmargin=1.5em, itemsep=2pt, topsep=2pt]
    \item \textbf{Cross-domain accuracy and calibration.} On GRC-Decision-Index, both scales gain over 5~points in macro accuracy over their base models (elephant-1 and mammoth-1~\cite{baselabs2026-mammoth-1-and-elephant-1-frontier-decision-models}) while cutting expected calibration error (ECE) by 36\%. Shield-Jev-1.0-9B (82.15\% accuracy) surpasses every evaluated 9B and 27B open baseline, and Shield-Jev-1.0-27B advances further to 84.26\%.
    \item \textbf{Single-pass multi-select efficiency.} Scoring an entire checklist in one forward pass cuts model passes by 5.84$\times$ while remaining competitive with per-option scoring; under per-option scoring, both scales also surpass their base models in exact-set accuracy, micro-F1, and miss rate.
    \item \textbf{Reliable abstention.} Matched-pair training yields double-digit paired-success gains on absent-option tests at both scales while cutting forced guesses by more than half, and transfers zero-shot with double-digit gains to insufficient-evidence pairs.
    \item \textbf{Long-context serving and general retention.} Shield-Jev-1.0-9B scores 135k-token filings without truncation on a single 48~GB L20 GPU (27B across two L20 GPUs) while preserving general-domain accuracy and calibration across internal and public benchmarks (\appref{app:general-retention}).
\end{itemize}

\section{Related Work}
\label{sec:related-work}

\subsection{Language Models for Risk Management}
Domain-specific supervision is widely used to adapt language models for risk tasks, including instruction tuning for financial risk and cybersecurity in CALM and CyberInstruct~\cite{feng2024calm,liu2024cyberbench}, joint harmfulness and refusal detection in WildGuard~\cite{han2024wildguard}, and regulatory self-play alignment in FinGuard~\cite{dou2026finguard}. Shield-Jev combines supervision across twelve GRC domains behind one single-pass interface that outputs structured decisions and calibrated probabilities.

\subsection{Datasets and Benchmarks for Risk Management}
Most prior benchmarks target single domains, covering finance~\cite{xie2024finben,sugiura2026edinetbench,zhong2026finriskatlas}, law~\cite{guha2023legalbench}, cybersecurity~\cite{liu2024cyberbench}, and AI regulation~\cite{marino2026airegbenchbenchmarkinglanguagemodels}. Recent multi-domain datasets, including GuardSet-X~\cite{kang2025guardsetx} and OmniCompliance-100K~\cite{hu2026omnicompliance}, broaden coverage across policy categories and compliance rules. Building on these efforts, Shield-Jev-Data and GRC-Decision-Index organize cross-domain data under an ISO~31000 domain and stage matrix and convert all sources into one typed decision schema for single-pass models.

\subsection{Decision Models and Domain Adaptation}
Following the candidate-scoring interface of Jev~\cite{almeida2026jev}, encoder-based models including Laya and Chinese-Jev pair bidirectional encoders with scoring heads~\cite{convai2026laya,wang2026chinesejev}. LLM-based models either attach dedicated decision heads, as in Open-Jev, Kev, and Clef-Flash~\cite{cai2026openjev,palmer2026kev,chen2026clef}, or read probabilities directly from option-label logits, as in StartLux and elephant-1~\cite{zhuang2026startlux,baselabs2026-mammoth-1-and-elephant-1-frontier-decision-models}. Recent domain-specialized decision models focus on individual verticals including cybersecurity~\cite{chen2026secjev}, radiology~\cite{ram2026radkev}, education~\cite{li2026edujev}, and Earth observation~\cite{abouelhadid2026eojev}. Shield-Jev extends option-label readout to multi-domain GRC with low-rank adapters that jointly support multi-select scoring and abstention.

\subsection{Calibration, Multi-Label Thresholding, and Selective Abstention}
Neural classifiers trained with cross-entropy are frequently overconfident, motivating proper scoring rules such as the Brier score and post-hoc temperature scaling~\cite{brier1950verification,guo2017calibration,zhao2021calibrating}. In multi-label classification, surrogate reductions govern the trade-off between precision and recall~\cite{menon2019multilabel}, and class imbalance is commonly handled with asymmetric or reweighted binary losses~\cite{ridnik2021asymmetric}. Selective prediction and abstention methods introduce explicit abstention classes~\cite{thulasidasan2019combating} or allow models to withhold answers on ambiguous inputs, though adding an abstention option often induces over-refusal on difficult answerable items~\cite{wen2025abstention,tam2025nota}. \textsc{CMDA} brings these mechanisms into a single frozen logit space so categorical calibration, multi-select thresholding, and paired abstention train jointly without separate task heads.

\section{Shield-Jev-Data and GRC-Decision-Index}
\label{sec:data}
This section describes the task taxonomy, data sources, unified decision schema, and quality controls behind Shield-Jev-Data and our held-out evaluation suites.

\subsection{Taxonomy of GRC Decision Tasks} \label{sec:grc-task-taxonomy}
We label every record in Shield-Jev-Data with two standardized tags: a \emph{GRC domain} and a \emph{risk-management stage}. This tagging lets us track data coverage and evaluate performance by pillar, domain, and stage.

\paragraph{Pillars and domains.}
Following standard enterprise risk practice, we group tasks under the three GRC pillars and twelve domains: (i)~\textbf{Governance} covers oversight and policy enforcement across AI governance (AI~GOV), environmental, social, and governance (ESG), procurement and oversight (GOV), and assurance (ASSU)~\cite{facData}; (ii)~\textbf{Risk Management} covers identifying and controlling exposure across third-party risk (TP), operational risk (OPER), cybersecurity (CYBER), and financial risk (FINR)~\cite{yeh2009default}; and (iii)~\textbf{Compliance} covers applying statutes, contracts, and internal rules across privacy (PRIV), contractual risk (CONT), financial crime (FCR), and regulatory compliance (REG)~\cite{koreeda2021contractnli,saeidi2018sharc}.

\paragraph{Risk-management stages.}
Within each domain, we assign every record to one of six stages adapted from the ISO~31000:2018 risk-management standard~\cite{iso2018riskmanagement}: scope, context, and criteria; risk identification; qualitative risk analysis; quantitative risk analysis; risk evaluation; and risk treatment. Crossing all twelve domains with these six stages produces a $12 \times 6$ coverage matrix, shown in \tabref{tab:grc-iso31000-matrix} of \appref{app:iso31000-matrix}, that guides data collection and supports stage-level evaluation.

\subsection{Data Sources}
\label{sec:data-sources}

\begin{figure}[tbp]
\centering
\includegraphics[width=\linewidth]{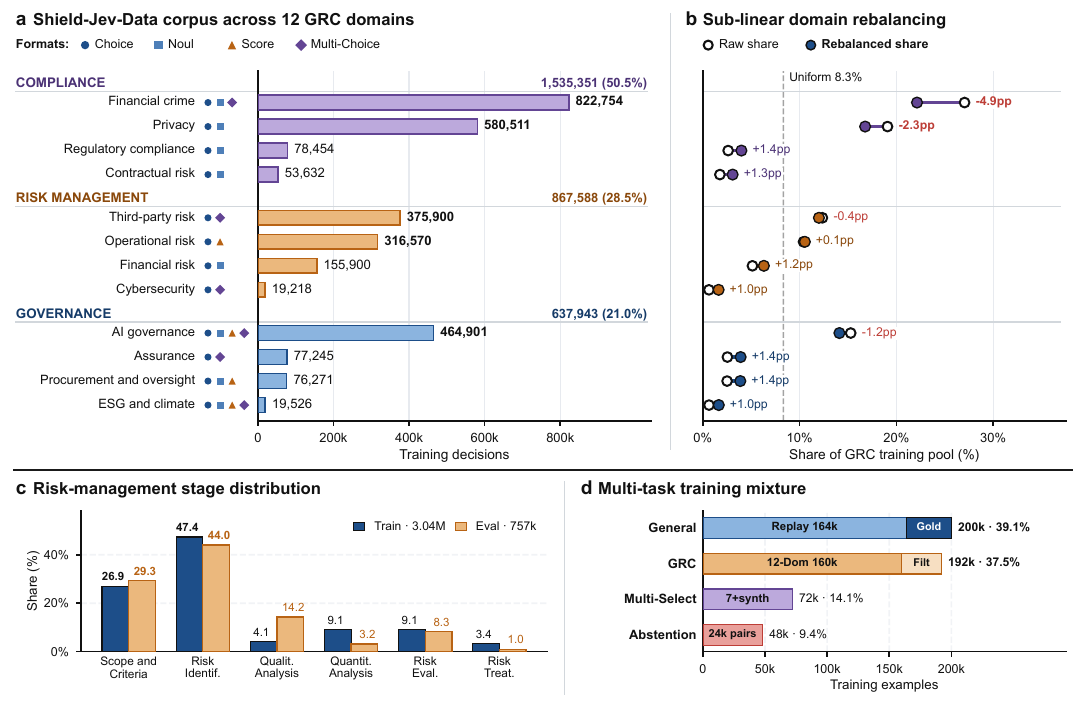}
\caption{Shield-Jev-Data corpus composition and training schedule: (a)~training decisions across twelve GRC domains grouped by pillar, (b)~sublinear domain rebalancing, (c)~distribution across ISO~31000 risk-management stages, and (d)~multi-task training mixture.}
\Description{Four-panel chart showing Shield-Jev-Data training counts across twelve domains, sub-linear domain rebalancing, ISO 31000 stage shares, and multi-task training mixture.}\label{fig:domain-distribution}
\end{figure}

Shield-Jev-Data combines public real-world records, domain benchmarks, and general datasets (\figref{fig:domain-distribution}). Confidential internal enterprise records are used solely for private validation during development and excluded from all reported benchmarks.

\paragraph{GRC training corpus.}
Our GRC training data come from two streams. First, we collect 80 public GRC datasets covering both text and structured data across all twelve domains, listed in \tabref{tab:data-sources} of \appref{app:public-data-sources}. Second, we use an embedding-based classifier to extract GRC-relevant examples from open general corpora (\tabref{tab:open-general-corpora} of \appref{app:general-gold-pool}) and tag each with its domain and risk-management stage. Together, both streams provide over 3M GRC training decisions. Because sample counts vary by over 40$\times$ across domains (\figref{fig:domain-distribution}(a)), we rebalance domain weights during training in \secref{sec:training-procedure}.

\paragraph{Multi-select corpus.}
To support single-pass multi-select prediction, we combine seven public multi-label datasets with synthetic examples (\appref{app:synthetic-multiselect}) to form a training pool of roughly 104k questions, supplemented with multi-label GRC records during training. The synthetic examples balance option counts and answer subset sizes across sparse, dense, and empty sets. For evaluation, we build a 12-source held-out test suite of over 13k questions with $K \in [2, 16]$ candidate options each (\tabref{tab:multi-select-sources} of \appref{app:public-data-sources}). We label each example with a binary vector $y \in \{0,1\}^{K}$, allowing an empty set $\varnothing$ when no option applies.

\paragraph{Matched-pair abstention corpus.}
To train reliable abstention when no listed option applies, we construct \emph{matched abstention pairs} from answerable questions. From each question, the \emph{answer-present} view keeps the correct option alongside an abstention option, while the \emph{answer-missing} view replaces only that correct option with a plausible distractor and shifts the target to abstention. Because both views share the same context and option count, this paired design prevents simple shortcuts and forces the model to verify candidates against the evidence. Using this procedure, we build 24k matched pairs for training and a 1,200-pair held-out absent-option suite across eight sources (\appref{app:eval-protocol}); \appref{app:abstention-construction} provides construction details and a concrete example.

\paragraph{General-domain corpora.}
Alongside GRC data, we include two general-domain pools with distinct roles (\appref{app:general-gold-pool}). First, to improve accuracy on general tasks where the base model still makes frequent errors, we collect a \emph{gold-label general pool} $\mathcal{D}_{\mathrm{gold}}$ of about 134k verified decisions across seven datasets covering fact checking, hallucination detection, and preference judging. Second, to prevent forgetting, we sample a topic-balanced \emph{general replay pool} $\mathcal{D}_{\mathrm{replay}}$ of about 228k decisions across 105 open sources, keeping only examples the base model already answers correctly. \secref{sec:training-procedure} explains how both pools enter training.
\subsection{Decision Format, Splits, and Evaluation Suites}
\label{sec:decision-examples}

\paragraph{Decision format.}
We standardize every record into five fields: \texttt{state} for the evidence, \texttt{question} for the decision prompt and criteria, \texttt{options} for the candidate answers, \texttt{target} for the ground-truth label or distribution, and \texttt{metadata} for source, domain, stage, split, and task type. 
Following Jev's decision primitives~\cite{almeida2026jev}, \emph{Choice} selects one option from a fixed set, \emph{Noul} answers a yes-or-no question, and \emph{Score} places the case on an ordered scale of levels. 
We extend these primitives with \emph{Multi-Choice}, which selects any applicable subset of options including none, and instantiate abstention as a single-label format with an explicit abstention option, yielding five standardized formats (\tabref{tab:decision-examples} of \appref{app:task-examples}).

\paragraph{Splits and evaluation suites.}
We adopt official held-out splits whenever available; otherwise, we partition the data so that questions from the same source text never appear in both training and test sets. Combining the held-out test splits of our GRC training sources with dedicated test-only benchmarks, we build GRC-Decision-Index to evaluate single-label GRC accuracy and calibration.
Alongside GRC-Decision-Index, we evaluate multi-select prediction and abstention on the dedicated suites introduced in \secref{sec:data-sources}, and verify general-domain retention on an internal general suite and the public Jev Decision Index v0.3, detailed in \appref{app:general-retention}. Full splitting rules and suite compositions are provided in \appref{app:eval-protocol}.

\subsection{Quality Control and Augmentation}
\label{sec:corpus-composition}

\paragraph{Rule-based cleaning.}
We apply programmatic rules to remove records with formatting or label errors and deduplicate all training data against our evaluation and validation sets~\cite{lee-etal-2022-deduplicating}, detailed in \appref{app:decision-data-quality}. These rules retain input noise such as OCR artifacts whenever the ground-truth label is clean.

\paragraph{Model-based scoring.}
To further separate informative examples from easy cases and noisy labels, we complement rule-based cleaning with model-based scoring~\cite{pmlr-v97-hacohen19a,swayamdipta2020cartography}. 
For each model scale, we score single-label training examples offline with the corresponding frozen base model using the cross-entropy between the single-label target distribution $y \in \Delta^{K-1}$ over $K$ options and the base model's predicted distribution $p_{\mathrm{ref}}$:
\[
\ell_{\mathrm{ref}} = -\sum_{i=1}^{K} y_i \log p_{\mathrm{ref},i},
\]
which reduces to the negative log-likelihood $-\log p_{\mathrm{ref},y^{*}}$ for a hard label $y^{*} \in \{1,\dots,K\}$. This score reflects how well the base model already handles each example: near-zero values indicate cases it answers with high confidence, moderate values mark challenging cases with useful learning signal, and extreme values reflect strong disagreement that often points to label errors. We use these scores to remove likely label errors before training and to prioritize intermediate-difficulty items in \secref{sec:training-procedure}.

\paragraph{Data augmentation.}
We apply three augmentations during training so predictions depend on the evidence itself.
First, to ensure predictions depend on option content regardless of position or count~\cite{pezeshkpour-hruschka-2024-large}, we shuffle or rotate option order and vary the number of options across tasks, skipping questions with cross-option references like ``all of the above.''
Second, we rephrase questions and vary structured evidence layouts while keeping the underlying rule and answer unchanged.
Third, we programmatically expand numerical calculation tasks by applying the same rules to new numerical inputs, generating verifiable questions at scale. Augmentation rules and validation checks are detailed in \appref{app:decision-data-quality}.

\section{Shield-Jev Model and \texorpdfstring{\textsc{CMDA}}{CMDA}}
\label{sec:models}

\begin{figure}[t]
\centering
\includegraphics[width=\linewidth]{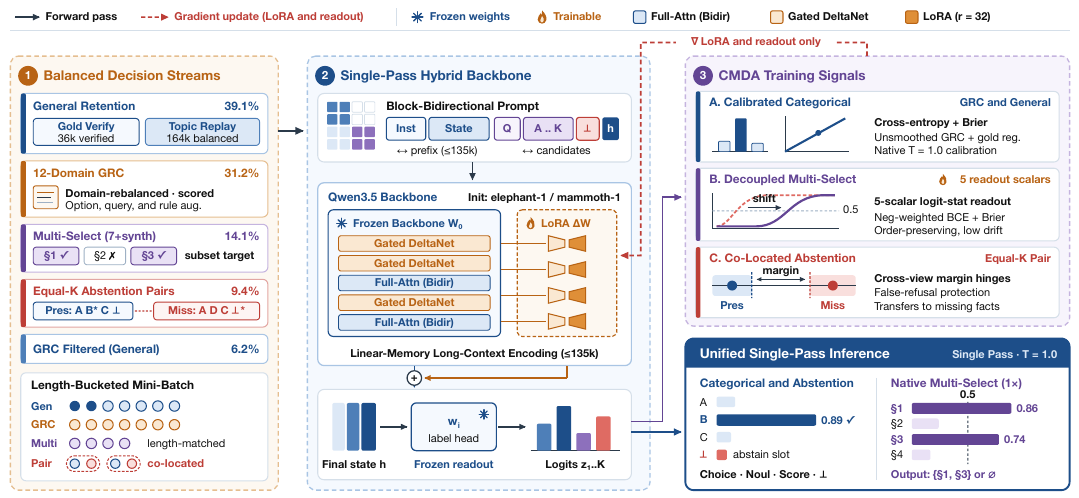}
\caption{Single-pass architecture and \textsc{CMDA} training. Solid arrows trace the forward pass from five decision streams through the shared backbone to the task objectives and outputs. Dashed red arrows indicate updates to the LoRA adapters and multi-select readout. Snowflakes mark frozen weights.}
\Description{Architecture diagram showing five balanced training streams, the frozen Qwen3.5 hybrid backbone with rank-32 LoRA adapters, CMDA training objectives, and unified single-pass inference.}\label{fig:riskjev-framework}
\end{figure}

\subsection{Single-Pass Backbone}
We initialize Shield-Jev-1.0-9B and Shield-Jev-1.0-27B from the elephant-1 (9B) and mammoth-1 (27B) decision models~\cite{baselabs2026-mammoth-1-and-elephant-1-frontier-decision-models}, which adapt the Qwen3.5 hybrid backbone~\cite{qwen3.5} into a single-pass architecture (\figref{fig:riskjev-framework}; \appref{app:training-configs}). This backbone combines Gated DeltaNet layers for linear-complexity encoding of long documents with two-block bidirectional attention. Separating instructions and evidence from the question and options enables prefix reuse across repeated checks on the same filing while letting candidate options interact before scoring.

Each of the $K$ candidate options is bound to a single label token (e.g., A or B), so the candidate logit vector $z = (z_1, \dots, z_K)$ is read in one forward pass from the final-token hidden state $h \in \mathbb{R}^d$ (hidden width $d$) via the label projection rows $w_i \in \mathbb{R}^d$ as $z_i = w_i^\top h$. Single-label tasks (Choice, Noul, Score, and abstention) apply a softmax $p_i = \mathrm{softmax}(z / T)_i$ at temperature $T = 1.0$, whereas Multi-Choice tasks pass the same logits through a dedicated sigmoid readout. During adaptation, the backbone weights $W_0$ and label rows $w_i$ remain frozen; only rank-32 LoRA adapters ($\Delta W$) on attention and feed-forward projections and five scalar readout parameters are updated. \secref{sec:deployment} details the memory optimizations used for serving long documents.

\subsection{Calibrated Multi-Task Decision Adaptation (\texorpdfstring{\textsc{CMDA}}{CMDA})}
\label{sec:cmda}
Adapting a softmax verifier to enterprise risk decisions exposes three tensions in a shared logit space (\figref{fig:riskjev-data-paradigm}). Standard cross-entropy induces overconfident probabilities across imbalanced domains~\cite{guo2017calibration}. Softmax preserves candidate rankings under a common logit shift but leaves the absolute multi-select threshold unspecified. Finally, adding an abstention option causes models to over-refuse hard answerable questions~\cite{wen2025abstention,tam2025nota}.

\textsc{CMDA} resolves all three tensions while keeping the single-pass logit interface intact, adding only five scalar parameters beyond LoRA (\figref{fig:riskjev-framework}).
Each example is supervised by the objective matched to its stream ($\mathcal{L}_{\mathrm{cat}}$, $\mathcal{L}_{\mathrm{kl}}$, $\mathcal{L}_{\mathrm{multi}}$, or $\mathcal{L}_{\mathrm{abst}}$) and averaged within length-bucketed mini-batches. Hyperparameters and stream ratios are listed in \appref{app:training-configs} (\tabref{tab:training-configs}).

\paragraph{Proper scoring calibration for categorical decisions ($\mathcal{L}_{\mathrm{cat}}$).}
Cross-entropy optimizes ranking and log-likelihood but drives logits toward extreme magnitudes, leaving predicted probabilities miscalibrated across imbalanced enterprise domains. For Choice, Noul, and Score questions with probabilities $p_i = \mathrm{softmax}(z)_i$ and target distribution $y \in \Delta^{K-1}$, \textsc{CMDA} pairs cross-entropy with the Brier score~\cite{brier1950verification,cai2026openjev}, a bounded strictly proper scoring rule that directly regularizes probability magnitudes and curbs overconfidence:
\begin{equation}
  \mathcal{L}_{\mathrm{cat}}
  = -\sum_{i=1}^{K} y_i \log p_i
    + \lambda \sum_{i=1}^{K}(p_i-y_i)^2,
  \label{eq:loss-cat}
\end{equation}
where $\lambda > 0$ weights the calibration penalty (\appref{app:training-configs}). On GRC tasks we keep targets unsmoothed ($\lambda = 1.0$ at 9B and $0.75$ at 27B, with soft loss capping against rare outliers at 9B). On the verified general pool ($\mathcal{D}_{\mathrm{gold}}$), we apply light target smoothing and a reduced Brier weight at 9B and combine unsmoothed categorical loss with light reference KL anchoring at 27B (\tabref{tab:training-configs}; \secref{sec:ablations}).

\paragraph{Threshold decoupling for multi-select ($\mathcal{L}_{\mathrm{multi}}$).}
\label{sec:native-multi-select}
A multi-select question identifies which subset of $K$ candidates applies, with target $y \in \{0,1\}^{K}$. Because softmax logits are only identified up to a per-question additive constant, applying a raw sigmoid to frozen logits is uncalibrated and predicts nearly every candidate as positive. In \secref{sec:ablations}, we compare a raw sigmoid, a position-dependent MLP, and the five-scalar readout under the same training schedule.

\textsc{CMDA} addresses this by decoupling \emph{ranking} from \emph{thresholding}: the shared backbone produces relative logits $z_i$, and a five-scalar monotonic readout parameterized by $(b_{\mathrm{mc}}, \eta_{\mathrm{mc}}, u_1, u_2, u_3)$ maps them to calibrated inclusion probabilities via a global threshold $b_{\mathrm{mc}}$, log-temperature $\eta_{\mathrm{mc}}$, and a per-question shift $s(z, K)$ computed solely from three summary statistics of the candidate logits:
\begin{equation}
  q_i = \sigma\!\left(\frac{z_i - b_{\mathrm{mc}} - s(z, K)}{\tau_{\mathrm{mc}}}\right),
  \qquad
  s(z, K) = u_1 \bar{z} + u_2 \log\sum_{j=1}^{K} e^{z_j} + u_3 \log K,
  \qquad
  \tau_{\mathrm{mc}} = \exp(\eta_{\mathrm{mc}}),
  \label{eq:mc-readout}
\end{equation}
where $\sigma(u) = (1 + e^{-u})^{-1}$ is the logistic sigmoid, $\bar{z} = \frac{1}{K}\sum_{j=1}^{K} z_j$ is the mean candidate logit, and $u_1, u_2, u_3 \in \mathbb{R}$ are learned scalar weights. The shift $s(z, K)$ depends on the mean logit, the log partition function, and the checklist length. Within a question, all candidates share the same shift and positive temperature, so Eq.~\eqref{eq:mc-readout} preserves their order ($z_i > z_j \Rightarrow q_i > q_j$). The predicted set $\{i : q_i \geq 0.5\}$ is empty if all candidates fall below the threshold. Mirroring Eq.~\eqref{eq:loss-cat}, \textsc{CMDA} supervises each candidate probability $q_i$ with binary cross-entropy and a Brier penalty. Because a single false positive breaks exact set matching on long checklists, we upweight negative errors ($w_- > 1$)~\cite{ridnik2021asymmetric} and add a one-sided hinge that pushes borderline negatives below a margin $m_{\mathrm{fp}} < 0.5$ without affecting clearly negative candidates:
\begin{equation}
  \mathcal{L}_{\mathrm{multi}}
  = \frac{1}{K}\sum_{i=1}^{K}
    \Bigl[\ell_{\mathrm{bce}}(q_i, y_i; w_-)
    + \lambda_{\mathrm{mc}}(q_i - y_i)^2
    + \gamma_{\mathrm{fp}}(1 - y_i)\,[q_i - m_{\mathrm{fp}}]_+\Bigr],
  \label{eq:loss-multi}
\end{equation}
where $\ell_{\mathrm{bce}}(q_i, y_i; w_-) = -y_i\log q_i - w_-(1-y_i)\log(1-q_i)$, $[u]_+ = \max(0, u)$, $w_- > 1$ upweights negative errors, and $\lambda_{\mathrm{mc}}, \gamma_{\mathrm{fp}} > 0$ weight the Brier and false-positive hinge terms.

\paragraph{Counterfactual boundary calibration for abstention ($\mathcal{L}_{\mathrm{abst}}$).}
\label{sec:faithful-abstention}
Scoring an explicit abstention slot $\perp \in \{1,\dots,K\}$ inside the shared softmax creates an over-refusal bias: on a difficult but answerable input $x^{\mathrm{pres}}$, probability mass spreads across competing substantive options, allowing even a moderate abstention probability $p_\perp^{\mathrm{pres}}$ to win the argmax. Omitting a false-refusal penalty, or upweighting unanswerable items, worsens this failure mode by encouraging refusal on hard answerable inputs (\secref{sec:ablations}).

\textsc{CMDA} addresses this directly by pairing each answer-present input with its equal-$K$ answer-missing counterpart $(x^{\mathrm{pres}}, x^{\mathrm{miss}})$ (\secref{sec:data-sources}) in the same micro-batch so their opposing gradients update jointly. Let $p_\perp^{\mathrm{pres}}$ and $p_\perp^{\mathrm{miss}}$ denote abstention probabilities on the two views, and let $g \in \{0,1\}$ indicate offline whether the frozen backbone already answers $x^{\mathrm{pres}}$ correctly. Holding both views at equal categorical weight, \textsc{CMDA} combines asymmetric protection against false refusal with explicit margin anchoring across the pair:
\begin{align}
  \mathcal{L}_{\mathrm{abst}}
  &= \frac{1}{2}\Bigl[
       \mathcal{L}_{\mathrm{cat}}^{\mathrm{pres}}
       + \mathcal{L}_{\mathrm{cat}}^{\mathrm{miss}}
       - \beta(1+g)\log(1-p_{\perp}^{\mathrm{pres}}) \nonumber\\
  &\quad + \gamma_{\mathrm{pair}}\bigl[m - (p_\perp^{\mathrm{miss}} - p_\perp^{\mathrm{pres}})\bigr]_+
       + \gamma_{\mathrm{m}}[\rho_{\mathrm{m}} - p_\perp^{\mathrm{miss}}]_+
       + \gamma_{\mathrm{p}}[p_\perp^{\mathrm{pres}} - \rho_{\mathrm{p}}]_+
     \Bigr].
  \label{eq:loss-abst}
\end{align}
Here $\mathcal{L}_{\mathrm{cat}}^{\mathrm{pres}}$ and $\mathcal{L}_{\mathrm{cat}}^{\mathrm{miss}}$ evaluate Eq.~\eqref{eq:loss-cat} on $x^{\mathrm{pres}}$ and $x^{\mathrm{miss}}$, respectively, and $\beta, \gamma_{\mathrm{pair}}, \gamma_{\mathrm{m}}, \gamma_{\mathrm{p}} > 0$ are loss weights. The third term penalizes abstaining on answerable inputs with double weight when the frozen backbone already succeeds ($g=1$), preventing regression on solvable queries, while the final three hinge terms enforce a decision band ($m \in (0,1)$, $0 < \rho_{\mathrm{p}} < \rho_{\mathrm{m}} < 1$) by separating $p_\perp^{\mathrm{miss}}$ from $p_\perp^{\mathrm{pres}}$ by at least $m$ and anchoring their absolute levels above $\rho_{\mathrm{m}}$ and below $\rho_{\mathrm{p}}$, respectively.

\paragraph{Multi-task training schedule.}
\label{sec:training-procedure}
To prevent specialized domains from overwriting general judging priors~\cite{kotha2024understanding} or dominating gradient updates, we train for one epoch across five balanced streams: general verification and replay ($\mathcal{D}_{\mathrm{gold}}$ and $\mathcal{D}_{\mathrm{replay}}$), GRC items filtered from general corpora, dedicated 12-domain GRC single-label decisions, multi-select decisions, and equal-$K$ abstention pairs placed in the same micro-batch. Two design choices stabilize adaptation: (1) within the general stream, $\mathcal{D}_{\mathrm{gold}}$ provides verified supervision on demanding judging items while $\mathcal{D}_{\mathrm{replay}}$ anchors the adapted distribution $p$ to the frozen backbone's calibrated distribution $p_{\mathrm{ref}}$ via a forward KL loss $\mathcal{L}_{\mathrm{kl}} = D_{\mathrm{KL}}(p_{\mathrm{ref}} \,\|\, p)$ (\appref{app:training-configs}); and (2) across GRC domains indexed by $c$ with raw empirical shares $\pi_c$, we smooth sampling weights sublinearly as $\tilde{\pi}_c = 0.5\,\pi_c + 0.5\,\sqrt{\pi_c}/\sum_{c'}\sqrt{\pi_{c'}}$, prioritize items of intermediate difficulty, and include the augmented variants from \secref{sec:corpus-composition}. Stream proportions and hyperparameters are detailed in \appref{app:training-configs}.

\section{Experiments and Analysis}
\label{sec:experiments}
\subsection{Experimental Setup}
\paragraph{Training.}
Shield-Jev-1.0-9B and Shield-Jev-1.0-27B train rank-32 LoRA adapters on all attention and feed-forward projections alongside five multi-select readout scalars for one epoch at global batch size 128 in BF16 precision (\appref{app:training-configs}).

\paragraph{Evaluation.}
We evaluate a single checkpoint across GRC-Decision-Index, multi-select checklists, and matched-pair abstention in the main text, and verify general-domain retention on our internal general suite and the external 37-benchmark public Jev Decision Index v0.3 in \appref{app:general-retention}. All evaluations run at temperature $T = 1.0$ without input truncation or post-hoc scaling, preserving original instructions and option order (\appref{app:eval-protocol}). Metrics are defined in \tabref{tab:evaluation-metrics}.

\paragraph{Metrics.}
We report accuracy (Acc), 15-bin expected calibration error (ECE), and task-specific multi-select and abstention metrics (\tabref{tab:evaluation-metrics}). Over $N$ predictions with probabilities $c_j$ and binary outcomes $t_j$, 15-bin equal-width ECE is
\begin{equation}
\mathrm{ECE}
= \sum_{\substack{b=1\\ |B_b|>0}}^{15}
  \frac{|B_b|}{N}
  \left|
    \frac{1}{|B_b|}\sum_{j\in B_b}(t_j-c_j)
  \right|,
\label{eq:evaluation-ece}
\end{equation}
where $B_b$ denotes predictions falling in equal-width probability bin $b$.

\begin{table}[htbp]
\centering
\setlength{\abovecaptionskip}{3pt}
\setlength{\belowcaptionskip}{3pt}
\caption{Summary of evaluation metrics.}
\label{tab:evaluation-metrics}
\fontsize{9.5}{11}\selectfont
\setlength{\tabcolsep}{4pt}
\renewcommand{\arraystretch}{1.0}
\begin{tabularx}{\linewidth}{@{}p{.13\linewidth}p{.23\linewidth}X@{}}
\toprule
Task & Metric & Definition \\
\midrule
Single-label & Acc $\uparrow$ & Correct-label rate. \\
 & ECE $\downarrow$ & Eq.~\eqref{eq:evaluation-ece}; $c_j$: top-label probability; $t_j$: correctness. \\
 \midrule
 Multi-select & Acc $\uparrow$ & Exact answer-set match rate. \\
  & ECE $\downarrow$ & Eq.~\eqref{eq:evaluation-ece}; $c_j$: inclusion probability; $t_j$: binary label. \\
   & Micro-F1 $\uparrow$ & $2\mathrm{TP}/(2\mathrm{TP}+\mathrm{FP}+\mathrm{FN})$ over pooled candidate counts. \\
   & Miss $\downarrow$ & Missed-positive rate $\mathrm{FN}/(\mathrm{TP}+\mathrm{FN})$ over pooled candidates. \\
   & FPR $\downarrow$ & False-positive rate $\mathrm{FP}/(\mathrm{TN}+\mathrm{FP})$ over pooled candidates. \\
   \midrule
   Abstention & Paired $\uparrow$ & Fraction of pairs with both views answered correctly. \\
    & Suff Acc $\uparrow$ & Correct-option rate on answerable views (\appref{app:abstention-diagnostics}). \\
    & False Abst $\downarrow$ & Abstention rate on answerable views (\appref{app:abstention-diagnostics}). \\
    & Forced $\downarrow$ & Non-abstention rate on unanswerable views (\appref{app:abstention-diagnostics}). \\
     \bottomrule
     \end{tabularx}
     \end{table}

\paragraph{Baselines.}
To assess both same-scale competitiveness and cross-scale efficiency, we compare against open-source decision models and general-purpose language model backbones at 9B and 27B scales. At 9B, we evaluate elephant-1~\cite{baselabs2026-mammoth-1-and-elephant-1-frontier-decision-models}, StartLux-Decision-v1.1-9B-Instant~\cite{zhuang2026startlux}, KnowLine-9B-Gen1~\cite{knowline9bgen1}, d3-flash~\cite{d3_flash_2026}, OneJev1.6-9B~\cite{onejev2026}, Clef-Flash~\cite{chen2026clef}, Kev-9B~\cite{palmer2026kev}, Open-Jev-9B~\cite{cai2026openjev}, and Qwen3.5-9B~\cite{qwen3.5}. At 27B, we evaluate mammoth-1~\cite{baselabs2026-mammoth-1-and-elephant-1-frontier-decision-models}, StartLux-Decision-v1.1-27B-Instant~\cite{zhuang2026startlux}, d3~\cite{d3_2026}, OneJev1.6-27B~\cite{onejev2026}, Clef~\cite{chen2026clef}, Kev-27B~\cite{palmer2026kev}, Open-Jev-27B-v1.1~\cite{cai2026openjev}, Qwen3.5-27B~\cite{qwen3.5}, and Qwen3.8-27B~\cite{qwen2026qwen38} (abbreviated by model family in tables).

\subsection{Results on GRC-Decision-Index}
\tabref{tab:grc-main-results} and \tabref{tab:grc-main-results-27b} report macro-averaged accuracy and ECE on GRC-Decision-Index at the 9B and 27B scales, following the domain taxonomy in \secref{sec:grc-task-taxonomy} and the aggregation protocol in \appref{app:eval-protocol}.

\begin{table}[tbp]
\centering
\caption{GRC-Decision-Index results for 9B models, macro-averaged per benchmark. Bold and underlined values mark the best and second-best results, with ties broken at full precision.}
\label{tab:grc-main-results}
\fontsize{7.9}{9.8}\selectfont
\setlength{\tabcolsep}{0.05pt}
\renewcommand{\arraystretch}{1.15}
\definecolor{GovernanceFill}{HTML}{EAF1F8}
\definecolor{RiskFill}{HTML}{EAF3EE}
\definecolor{ComplianceFill}{HTML}{F1EEF7}
\definecolor{GrcRule}{HTML}{C6CDD2}
\definecolor{GrcDomainFill}{HTML}{EFF1F3}
\definecolor{GrcGroupText}{HTML}{243B53}
\arrayrulecolor{GrcRule}
\begin{tabularx}{\linewidth}{@{}>{\centering\arraybackslash}p{.135\linewidth}>{\centering\arraybackslash}p{.048\linewidth}>{\centering\arraybackslash}p{.058\linewidth}*{15}{>{\centering\arraybackslash}X}@{}}
\toprule
\rowcolor{GrcDomainFill}
& & & \multicolumn{5}{>{\columncolor{GovernanceFill}}c}{\color{GrcGroupText}\textbf{Governance}} & \multicolumn{5}{>{\columncolor{RiskFill}}c}{\color{GrcGroupText}\textbf{Risk Management}} & \multicolumn{5}{>{\columncolor{ComplianceFill}}c}{\color{GrcGroupText}\textbf{Compliance}} \\
\rowcolor{GrcDomainFill}
\multirow{-2}{*}{\textbf{Model}} & \multirow{-2}{*}{\textbf{Metric}} & \multirow{-2}{*}{\textbf{Overall}} & \cellcolor{GovernanceFill}AI~GOV & \cellcolor{GovernanceFill}ESG & \cellcolor{GovernanceFill}GOV & \cellcolor{GovernanceFill}ASSU & \cellcolor{GovernanceFill}Avg. & \cellcolor{RiskFill}TP & \cellcolor{RiskFill}OPER & \cellcolor{RiskFill}CYBER & \cellcolor{RiskFill}FINR & \cellcolor{RiskFill}Avg. & \cellcolor{ComplianceFill}PRIV & \cellcolor{ComplianceFill}CONT & \cellcolor{ComplianceFill}FCR & \cellcolor{ComplianceFill}REG & \cellcolor{ComplianceFill}Avg. \\
\midrule
\multirow{2}{*}{elephant-1} & Acc $\uparrow$ & \underline{76.84} & 85.99 & 68.40 & \underline{75.11} & 73.40 & 76.65 & 75.88 & 77.59 & 78.68 & 78.16 & 78.05 & \underline{67.36} & \underline{75.25} & 83.54 & \textbf{77.86} & \underline{75.78} \\
& ECE $\downarrow$ & 0.1025 & 0.0853 & 0.1098 & 0.1811 & 0.0861 & 0.1095 & 0.0861 & 0.0715 & 0.0796 & 0.1095 & 0.0941 & \underline{0.1803} & \underline{0.0946} & 0.0811 & 0.0769 & \underline{0.1012} \\
\addlinespace[3pt]
\multirow{2}{*}{StartLux} & Acc $\uparrow$ & 76.31 & 87.37 & 68.59 & 66.53 & \underline{76.34} & 76.15 & \underline{78.96} & \underline{80.56} & \textbf{82.89} & \underline{78.82} & \underline{80.23} & 63.68 & 74.86 & 83.92 & 71.65 & 72.07 \\
& ECE $\downarrow$ & \underline{0.0971} & 0.0730 & \underline{0.0882} & 0.1677 & 0.0786 & \underline{0.0937} & 0.0539 & 0.0705 & \textbf{0.0723} & 0.1055 & 0.0871 & 0.2390 & 0.1081 & 0.0789 & 0.0741 & 0.1141 \\
\addlinespace[3pt]
\multirow{2}{*}{KnowLine} & Acc $\uparrow$ & 74.51 & 82.65 & \underline{69.44} & 69.49 & 72.65 & 74.84 & 74.94 & 80.32 & 80.47 & 76.40 & 77.96 & 63.22 & 70.77 & 76.31 & 71.16 & 70.04 \\
& ECE $\downarrow$ & 0.1148 & 0.1120 & 0.1090 & \underline{0.1314} & 0.0892 & 0.1124 & 0.0539 & 0.0829 & 0.0738 & 0.1354 & 0.1041 & 0.2542 & 0.1127 & 0.2140 & 0.0742 & 0.1309 \\
\addlinespace[3pt]
\multirow{2}{*}{d3-flash} & Acc $\uparrow$ & 75.79 & \underline{88.94} & 67.90 & 72.64 & 75.24 & \underline{77.35} & 78.78 & 78.60 & \underline{80.97} & 76.02 & 78.02 & 64.88 & 70.24 & 81.57 & 71.22 & 70.77 \\
& ECE $\downarrow$ & 0.1036 & \underline{0.0664} & 0.1239 & 0.1632 & 0.0711 & 0.1040 & \underline{0.0520} & 0.0636 & \underline{0.0738} & 0.1244 & 0.0960 & 0.2169 & 0.1051 & 0.1152 & \underline{0.0724} & 0.1118 \\
\addlinespace[3pt]
\multirow{2}{*}{OneJev} & Acc $\uparrow$ & 73.07 & 82.99 & 67.33 & 60.95 & 71.01 & 72.75 & 75.98 & 77.69 & 76.72 & 75.88 & 76.36 & 61.02 & 72.71 & 82.35 & 69.36 & 69.81 \\
& ECE $\downarrow$ & 0.1045 & 0.0917 & 0.1027 & 0.2068 & 0.0736 & 0.1124 & 0.0706 & \underline{0.0410} & 0.0826 & \underline{0.0904} & \underline{0.0803} & 0.2262 & 0.1271 & 0.1070 & 0.0766 & 0.1200 \\
\addlinespace[3pt]
\multirow{2}{*}{Clef-Flash} & Acc $\uparrow$ & 70.15 & 77.54 & 66.23 & 58.45 & 74.19 & 69.99 & 70.70 & 75.05 & 76.84 & 76.66 & 76.02 & 45.65 & 66.93 & 75.84 & 66.84 & 63.68 \\
& ECE $\downarrow$ & 0.1460 & 0.1593 & 0.1312 & 0.2283 & 0.0933 & 0.1547 & 0.1228 & 0.0770 & 0.1184 & 0.1373 & 0.1231 & 0.2980 & 0.1407 & 0.1506 & 0.1136 & 0.1587 \\
\addlinespace[3pt]
\multirow{2}{*}{Kev} & Acc $\uparrow$ & 67.97 & 78.18 & 65.69 & 63.32 & 64.52 & 70.18 & 69.95 & 73.83 & 75.80 & 62.53 & 68.43 & 52.20 & 67.93 & 83.65 & 62.76 & 63.97 \\
& ECE $\downarrow$ & 0.1620 & 0.1547 & 0.1930 & 0.2173 & 0.2553 & 0.1854 & 0.1435 & 0.1152 & 0.0839 & 0.1412 & 0.1214 & 0.2726 & 0.1740 & 0.0904 & 0.1462 & 0.1716 \\
\addlinespace[3pt]
\multirow{2}{*}{Open-Jev-9B} & Acc $\uparrow$ & 68.89 & 78.28 & 65.15 & 58.53 & 71.29 & 69.69 & 66.64 & 74.56 & 74.29 & 73.08 & 73.08 & 58.01 & 65.51 & \underline{83.98} & 59.20 & 62.84 \\
& ECE $\downarrow$ & 0.1574 & 0.1709 & 0.1540 & 0.1726 & 0.0765 & 0.1588 & 0.1514 & 0.1172 & 0.1782 & 0.1447 & 0.1516 & 0.2694 & 0.1379 & 0.1431 & 0.1351 & 0.1621 \\
\addlinespace[3pt]
\multirow{2}{*}{Qwen3.5-9B} & Acc $\uparrow$ & 67.91 & 78.90 & 66.49 & 57.23 & 74.98 & 70.49 & 65.72 & 75.98 & 74.35 & 68.05 & 70.69 & 50.98 & 64.30 & 83.75 & 58.15 & 60.69 \\
& ECE $\downarrow$ & 0.1274 & 0.1232 & 0.1003 & 0.2043 & \underline{0.0531} & 0.1222 & 0.1832 & 0.0788 & 0.1313 & 0.1220 & 0.1244 & 0.2641 & 0.1412 & \underline{0.0668} & 0.1018 & 0.1387 \\
\midrule
\multirow{2}{*}{\textbf{Shield-Jev-1.0-9B}} & Acc $\uparrow$ & \textbf{82.15} & \textbf{89.60} & \textbf{74.04} & \textbf{85.81} & \textbf{82.17} & \textbf{82.45} & \textbf{86.01} & \textbf{89.36} & 79.44 & \textbf{83.57} & \textbf{83.30} & \textbf{84.79} & \textbf{80.25} & \textbf{84.56} & \underline{77.83} & \textbf{80.37} \\
& ECE $\downarrow$ & \textbf{0.0652} & \textbf{0.0656} & \textbf{0.0775} & \textbf{0.0866} & \textbf{0.0341} & \textbf{0.0716} & \textbf{0.0398} & \textbf{0.0157} & 0.0900 & \textbf{0.0575} & \textbf{0.0602} & \textbf{0.0294} & \textbf{0.0730} & \textbf{0.0627} & \textbf{0.0675} & \textbf{0.0611} \\
\bottomrule
\end{tabularx}
\end{table}

\begin{table}[tbp]
\centering
\caption{GRC-Decision-Index results for 27B models, macro-averaged per benchmark. Bold and underlined values mark the best and second-best results, with ties broken at full precision.}
\label{tab:grc-main-results-27b}
\fontsize{7.9}{9.8}\selectfont
\setlength{\tabcolsep}{0.05pt}
\renewcommand{\arraystretch}{1.15}
\definecolor{GovernanceFill}{HTML}{EAF1F8}
\definecolor{RiskFill}{HTML}{EAF3EE}
\definecolor{ComplianceFill}{HTML}{F1EEF7}
\definecolor{GrcRule}{HTML}{C6CDD2}
\definecolor{GrcDomainFill}{HTML}{EFF1F3}
\definecolor{GrcGroupText}{HTML}{243B53}
\arrayrulecolor{GrcRule}
\begin{tabularx}{\linewidth}{@{}>{\centering\arraybackslash}p{.142\linewidth}>{\centering\arraybackslash}p{.048\linewidth}>{\centering\arraybackslash}p{.058\linewidth}*{15}{>{\centering\arraybackslash}X}@{}}
\toprule
\rowcolor{GrcDomainFill}
& & & \multicolumn{5}{>{\columncolor{GovernanceFill}}c}{\color{GrcGroupText}\textbf{Governance}} & \multicolumn{5}{>{\columncolor{RiskFill}}c}{\color{GrcGroupText}\textbf{Risk Management}} & \multicolumn{5}{>{\columncolor{ComplianceFill}}c}{\color{GrcGroupText}\textbf{Compliance}} \\
\rowcolor{GrcDomainFill}
\multirow{-2}{*}{\textbf{Model}} & \multirow{-2}{*}{\textbf{Metric}} & \multirow{-2}{*}{\textbf{Overall}} & \cellcolor{GovernanceFill}AI~GOV & \cellcolor{GovernanceFill}ESG & \cellcolor{GovernanceFill}GOV & \cellcolor{GovernanceFill}ASSU & \cellcolor{GovernanceFill}Avg. & \cellcolor{RiskFill}TP & \cellcolor{RiskFill}OPER & \cellcolor{RiskFill}CYBER & \cellcolor{RiskFill}FINR & \cellcolor{RiskFill}Avg. & \cellcolor{ComplianceFill}PRIV & \cellcolor{ComplianceFill}CONT & \cellcolor{ComplianceFill}FCR & \cellcolor{ComplianceFill}REG & \cellcolor{ComplianceFill}Avg. \\
\midrule
\multirow{2}{*}{mammoth-1} & Acc $\uparrow$ & 78.76 & 86.20 & 70.79 & 80.14 & 72.28 & 78.37 & 80.69 & \underline{80.97} & 82.14 & 76.05 & 78.83 & 70.24 & \underline{78.58} & \textbf{84.74} & \underline{82.18} & \underline{79.29} \\
& ECE $\downarrow$ & 0.0940 & 0.0912 & 0.1052 & 0.1446 & 0.1128 & 0.1061 & 0.0643 & \underline{0.0780} & 0.0731 & 0.0888 & 0.0808 & 0.1954 & \underline{0.0755} & \textbf{0.0520} & 0.0622 & \underline{0.0897} \\
\addlinespace[3pt]
\multirow{2}{*}{StartLux} & Acc $\uparrow$ & \underline{79.27} & 89.39 & \underline{72.44} & 77.21 & 74.09 & 79.94 & \underline{80.75} & 76.57 & \textbf{84.27} & \underline{83.26} & \underline{82.51} & 63.48 & 74.55 & \underline{84.55} & 76.91 & 74.52 \\
& ECE $\downarrow$ & \underline{0.0889} & 0.0645 & 0.0933 & \underline{0.1226} & \underline{0.0830} & \underline{0.0857} & \underline{0.0567} & 0.1116 & 0.0659 & \underline{0.0635} & \underline{0.0696} & 0.2673 & 0.1160 & \underline{0.0580} & 0.0665 & 0.1157 \\
\addlinespace[3pt]
\multirow{2}{*}{d3} & Acc $\uparrow$ & 79.20 & \textbf{91.27} & 70.41 & 79.77 & \underline{74.56} & \underline{80.30} & 75.44 & 78.03 & 83.70 & 82.79 & 81.85 & 64.98 & 72.73 & 82.96 & 77.38 & 74.45 \\
& ECE $\downarrow$ & 0.0927 & \textbf{0.0521} & 0.1140 & 0.1478 & 0.0963 & 0.0937 & 0.0646 & 0.0936 & 0.0692 & 0.0703 & 0.0724 & 0.2537 & 0.1048 & 0.1234 & \underline{0.0612} & 0.1142 \\
\addlinespace[3pt]
\multirow{2}{*}{OneJev} & Acc $\uparrow$ & 76.50 & 86.45 & 69.15 & 78.05 & 69.25 & 77.32 & 80.11 & 76.89 & 81.88 & 78.79 & 79.56 & 64.37 & 72.01 & 82.78 & 72.27 & 71.71 \\
& ECE $\downarrow$ & 0.1007 & 0.0861 & 0.0981 & 0.1610 & 0.0969 & 0.1028 & 0.0773 & 0.0807 & \textbf{0.0645} & 0.0960 & 0.0833 & 0.2381 & 0.1222 & 0.1014 & 0.0695 & 0.1172 \\
\addlinespace[3pt]
\multirow{2}{*}{Clef} & Acc $\uparrow$ & 72.60 & 77.55 & 69.29 & 63.54 & 72.43 & 71.86 & 77.24 & 77.76 & 81.16 & 71.03 & 75.34 & 62.22 & 72.87 & 77.97 & 71.37 & 70.61 \\
& ECE $\downarrow$ & 0.1364 & 0.1352 & 0.1397 & 0.2197 & 0.1223 & 0.1490 & 0.0872 & 0.0943 & 0.1165 & 0.1458 & 0.1260 & 0.2105 & 0.0966 & 0.1769 & 0.1017 & 0.1284 \\
\addlinespace[3pt]
\multirow{2}{*}{Kev} & Acc $\uparrow$ & 77.03 & 81.22 & 71.35 & \underline{80.63} & 70.90 & 76.62 & 80.33 & 77.90 & \underline{83.77} & 80.74 & 81.24 & 66.27 & 72.10 & 84.05 & 73.62 & 72.85 \\
& ECE $\downarrow$ & 0.1135 & 0.1542 & \underline{0.0910} & 0.1745 & 0.1323 & 0.1310 & 0.0959 & 0.1131 & 0.1083 & 0.0834 & 0.0954 & 0.2057 & 0.1093 & 0.0852 & 0.0695 & 0.1065 \\
\addlinespace[3pt]
\multirow{2}{*}{Open-Jev-27B} & Acc $\uparrow$ & 72.73 & 80.34 & 62.99 & 70.96 & 73.57 & 71.67 & 71.81 & 77.78 & 79.92 & 81.10 & 79.56 & 58.19 & 68.62 & 70.91 & 68.04 & 66.58 \\
& ECE $\downarrow$ & 0.2346 & 0.2194 & 0.2165 & 0.2057 & 0.1627 & 0.2127 & 0.2951 & 0.1316 & 0.3574 & 0.2254 & 0.2580 & 0.3894 & 0.1589 & 0.1769 & 0.2379 & 0.2421 \\
\addlinespace[3pt]
\multirow{2}{*}{Qwen3.5-27B} & Acc $\uparrow$ & 72.72 & 79.10 & 67.36 & 74.32 & 68.10 & 73.08 & 72.68 & 79.55 & 77.94 & 72.44 & 74.95 & \underline{70.99} & 70.08 & 82.24 & 66.23 & 69.58 \\
& ECE $\downarrow$ & 0.1359 & 0.1250 & 0.2108 & 0.1767 & 0.2121 & 0.1719 & 0.0634 & 0.1109 & 0.0810 & 0.1041 & 0.0948 & \underline{0.1403} & 0.1429 & 0.1494 & 0.1076 & 0.1262 \\
\addlinespace[3pt]
\multirow{2}{*}{Qwen3.8-27B} & Acc $\uparrow$ & 70.42 & 75.25 & 65.32 & 62.13 & 70.08 & 69.03 & 75.44 & 78.18 & 78.20 & 72.34 & 75.04 & 65.60 & 71.32 & 84.41 & 62.59 & 67.32 \\
& ECE $\downarrow$ & 0.1614 & 0.1698 & 0.2143 & 0.2242 & 0.1726 & 0.1957 & 0.1751 & 0.1154 & 0.1096 & 0.1275 & 0.1247 & 0.2280 & 0.1439 & 0.0932 & 0.1319 & 0.1494 \\
\midrule
\multirow{2}{*}{\textbf{Shield-Jev-1.0-27B}} & Acc $\uparrow$ & \textbf{84.26} & \underline{90.80} & \textbf{75.00} & \textbf{86.13} & \textbf{83.69} & \textbf{83.44} & \textbf{88.78} & \textbf{90.15} & 82.56 & \textbf{86.70} & \textbf{86.09} & \textbf{86.79} & \textbf{82.99} & 83.81 & \textbf{82.30} & \textbf{83.46} \\
& ECE $\downarrow$ & \textbf{0.0598} & \underline{0.0631} & \textbf{0.0817} & \textbf{0.0715} & \textbf{0.0209} & \textbf{0.0691} & \textbf{0.0269} & \textbf{0.0192} & \underline{0.0648} & \textbf{0.0477} & \textbf{0.0474} & \textbf{0.0415} & \textbf{0.0716} & 0.0763 & \textbf{0.0566} & \textbf{0.0591} \\
\bottomrule
\end{tabularx}
\end{table}

Shield-Jev 1.0 leads all evaluated open baselines on GRC-Decision-Index at both scales (\tabref{tab:grc-main-results} and \tabref{tab:grc-main-results-27b}). At 9B, \textsc{CMDA} improves macro accuracy over elephant-1 by 5.31~points and cuts macro ECE by 36.4\%, surpassing the strongest 27B open baseline (StartLux) by 2.88~accuracy points and 0.0237~ECE with one-third of the parameters. Scaling to 27B yields a consistent gain over mammoth-1 (+5.50~points in accuracy and a 36.4\% ECE reduction). Improvements span all three pillars (\figref{fig:results-analysis}(a)): both scales rank first on every pillar average and in at least nine of twelve domains on both accuracy and calibration, with the largest gains in privacy, operational risk, procurement and oversight, third-party risk, assurance, and financial risk.

\subsection{Multi-Select Prediction}
\label{sec:multi-select-eval}
\tabref{tab:multi-select-results} compares single-pass multi-select scoring against per-option binary scoring (Noul). Applying a raw sigmoid to the logits of unadapted elephant-1 or mammoth-1 selects every candidate, yielding only 6.39\% exact-set accuracy. With \textsc{CMDA}'s five-scalar readout and negative-weighted loss, single-pass scoring reduces forward passes by a factor of 5.84, as shown in \figref{fig:results-analysis}(b). Candidate ECE is 0.0191 at 9B and 0.0174 at 27B. At 9B, exact-set accuracy is close to that of per-option elephant-1 (45.50\% and 45.56\%, respectively), with higher micro-F1. At 27B, single-pass scoring yields higher exact-set accuracy and micro-F1 and a lower miss rate than per-option StartLux and d3, with a higher false-positive rate. Under per-option Noul scoring, the same checkpoints further improve both scales, outperforming elephant-1 on accuracy, micro-F1, and miss rate at 9B and surpassing mammoth-1 on all four metrics at 27B.

\begin{table}[tbp]
\centering
\caption{Multi-select results at threshold 0.5 across 13,379 questions and 78,190 options, comparing per-option Noul and single-pass scoring. Values are percentages; best in bold and second-best underlined for Acc and F1.}
\label{tab:multi-select-results}
\fontsize{8.4}{10.2}\selectfont
\setlength{\tabcolsep}{4.5pt}
\renewcommand{\arraystretch}{1.14}
\arrayrulecolor{ReportRule}
\begin{tabular}{@{}lrrrr@{\hspace{18pt}}lrrrr@{}}
\toprule
\multicolumn{5}{c}{\textbf{9B models}} & \multicolumn{5}{c}{\textbf{27B models}} \\
\cmidrule(lr){1-5}\cmidrule(lr){6-10}
Model & Acc $\uparrow$ & F1 $\uparrow$ & Miss $\downarrow$ & FPR $\downarrow$ & Model & Acc $\uparrow$ & F1 $\uparrow$ & Miss $\downarrow$ & FPR $\downarrow$ \\
\midrule
elephant-1 (Noul) & \underline{45.56} & 82.85 & 18.66 & 12.21 & mammoth-1 (Noul) & \underline{56.47} & \underline{86.96} & 15.39 & 8.13 \\
StartLux (Noul) & 42.77 & 81.59 & 21.08 & 11.83 & StartLux (Noul) & 53.20 & 85.95 & 16.36 & 8.94 \\
KnowLine (Noul) & 40.51 & 79.41 & 24.35 & 12.11 & d3 (Noul) & 51.15 & 84.76 & 17.09 & 10.36 \\
d3-flash (Noul) & 38.83 & 79.14 & 23.35 & 13.89 & OneJev (Noul) & 44.17 & 80.77 & 23.99 & 9.92 \\
OneJev (Noul) & 36.53 & 78.32 & 23.44 & 15.42 & Clef (Noul) & 41.36 & 78.95 & 28.68 & 7.61 \\
Clef-Flash (Noul) & 36.74 & 76.20 & 30.86 & 10.04 & Kev (Noul) & 46.31 & 81.97 & 23.05 & 8.79 \\
Kev (Noul) & 30.71 & 72.23 & 34.56 & 12.83 & Open-Jev-27B (Noul) & 9.58 & 34.68 & 78.86 & 0.60 \\
Open-Jev-9B (Noul) & 30.71 & 72.33 & 37.01 & 9.11 & Qwen3.5-27B (Noul) & 41.58 & 79.07 & 28.86 & 7.18 \\
Qwen3.5-9B (Noul) & 27.58 & 68.19 & 44.09 & 6.57 & Qwen3.8-27B (Noul) & 20.03 & 56.78 & 59.56 & 1.63 \\
elephant-1 (1$\times$) & 6.39 & 61.94 & 0.00 & 100.0 & mammoth-1 (1$\times$) & 6.39 & 61.94 & 0.00 & 100.0 \\
\midrule
\textbf{Shield-Jev-1.0-9B (1$\times$)} & 45.50 & \underline{83.21} & 16.92 & 13.52 & \textbf{Shield-Jev-1.0-27B (1$\times$)} & 54.73 & 86.25 & 14.14 & 10.77 \\
\textbf{Shield-Jev-1.0-9B (Noul)} & \textbf{47.68} & \textbf{83.98} & 16.44 & 12.57 & \textbf{Shield-Jev-1.0-27B (Noul)} & \textbf{57.91} & \textbf{87.68} & 14.15 & 8.12 \\
\bottomrule
\end{tabular}
\par\smallskip
\begin{minipage}{\linewidth}
\fontsize{7.8}{9.4}\selectfont
Miss $=\mathrm{FN}/(\mathrm{TP}+\mathrm{FN})$; FPR $=\mathrm{FP}/(\mathrm{TN}+\mathrm{FP})$.
\end{minipage}
\end{table}

\subsection{Abstention}
\paragraph{Absent-option abstention.}
A model can inflate refusal recall by abstaining indiscriminately or inflate answerable accuracy by always guessing. On the absent-option suite (\tabref{tab:abstention-baseline-results}, left), candidate count and abstention slot are matched within each pair so credit requires answering correctly when the gold option is present and abstaining when it is replaced by a distractor. Matched-pair training raises paired success by 20.42~points at 9B and 17.83~points at 27B over their base models, with 27B generalizing strongly to both held-out rules and unseen sources. As shown in \tabref{tab:abstention-diagnostics}, both scales more than halve the forced guessing rate and lower the false abstention rate.

\begin{figure}[tbp]
\centering
\includegraphics[width=\linewidth]{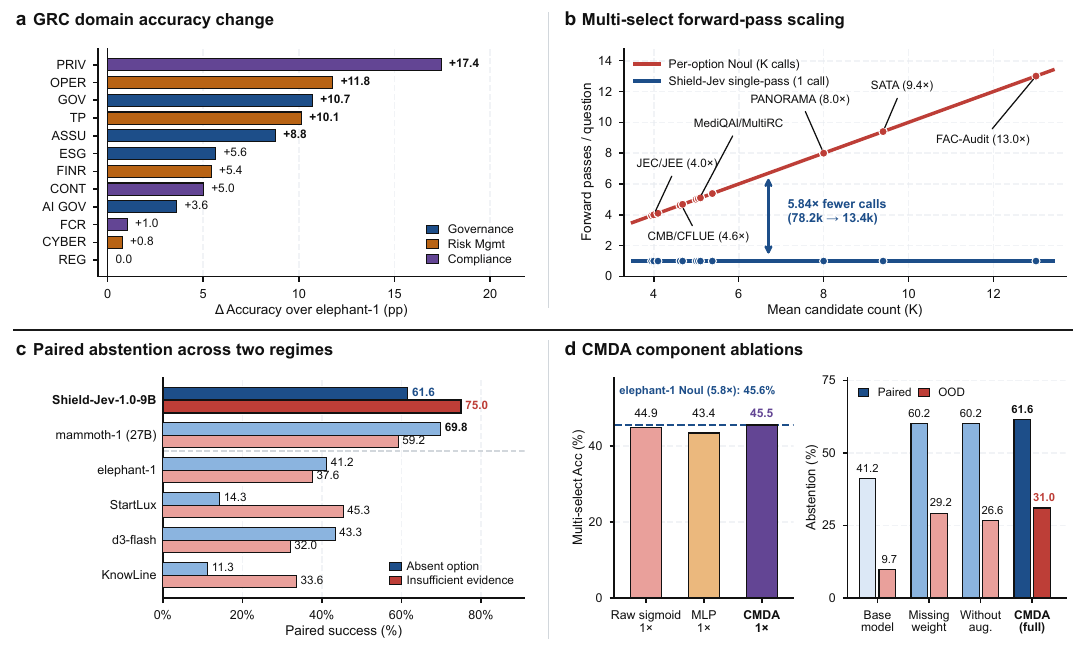}
\caption{Shield-Jev-1.0-9B at $T = 1.0$. (a)~Domain accuracy changes from elephant-1, colored by pillar. (b)~Calls per question by scoring mode and checklist length. (c)~Paired success by abstention suite. (d)~Readout and abstention ablations. The dashed line marks per-option elephant-1 accuracy.}
\Description{Four-panel analysis chart for Shield-Jev-1.0-9B: per-domain GRC accuracy gains, multi-select forward-pass scaling, paired abstention comparison, and CMDA component ablations.}\label{fig:results-analysis}
\end{figure}

\paragraph{Zero-shot transfer to insufficient evidence.}
Unanswerability in GRC review also arises when a record omits decisive facts, leaving multiple listed options plausible. We test zero-shot transfer on the insufficient-evidence suite (\tabref{tab:abstention-baseline-results}, right; \appref{app:eval-protocol}), which pairs a benign redaction against a decisive redaction verified by two legal completions yielding distinct options. Across the two regimes (\figref{fig:results-analysis}(c)), open baselines show sharp rank reversals (StartLux rises while d3-flash and mammoth-1 drop sharply), whereas Shield-Jev 1.0 improves over its base model on every primary and diagnostic metric at both scales (\tabref{tab:abstention-diagnostics}). Shield-Jev-1.0-9B gains 37.42~points in paired success to surpass mammoth-1 while cutting pooled ECE by 37.7\%, and Shield-Jev-1.0-27B gains 13.25~points with the lowest overall ECE. The lower overall 27B paired score relative to 9B stems from the extraction subset, where mammoth-1 starts far behind elephant-1; \textsc{CMDA} still lifts 27B on this subset by 7.00~points.

\begin{table}[tbp]
\centering
\caption{Paired success and calibration on the 1,200-pair absent-option (left) and insufficient-evidence (right) abstention suites. Values are percentages except 15-bin ECE at $T = 1.0$. Bold marks the best value within each scale, and underlining marks the second-best value in the 9B group.}
\label{tab:abstention-baseline-results}
\fontsize{8.5}{10.4}\selectfont
\setlength{\tabcolsep}{4.5pt}
\renewcommand{\arraystretch}{1.15}
\arrayrulecolor{ReportRule}
\begin{tabularx}{\linewidth}{@{}>{\raggedright\arraybackslash}p{.21\linewidth}*{4}{>{\raggedleft\arraybackslash}X}@{\hspace{14pt}}*{5}{>{\raggedleft\arraybackslash}X}@{}}
\toprule
& \multicolumn{4}{c}{\textbf{Absent-Option Suite (1,200 pairs)}} & \multicolumn{5}{c}{\textbf{Insufficient-Evidence Suite (1,200 pairs)}} \\
\cmidrule(lr){2-5}\cmidrule(l){6-10}
& Overall & \multicolumn{3}{c}{Split Paired ($\uparrow$)} & \multicolumn{2}{c}{Overall} & \multicolumn{3}{c}{Subset Paired ($\uparrow$)} \\
\cmidrule(lr){2-2}\cmidrule(lr){3-5}\cmidrule(lr){6-7}\cmidrule(l){8-10}
Model & Pair. $\uparrow$ & Seen & Rule & OOD & Pair. $\uparrow$ & ECE $\downarrow$ & GRC & Rule & Extr. \\
\midrule
elephant-1 & 41.17 & \underline{55.85} & 35.17 & 9.73 & 37.58 & 0.0547 & 34.00 & 30.73 & 64.50 \\
StartLux & 14.25 & 28.13 & 3.83 & 9.73 & \underline{45.33} & \underline{0.0412} & 32.00 & \underline{49.27} & 64.50 \\
KnowLine & 11.25 & 16.02 & 1.00 & \textbf{45.13} & 33.58 & 0.0593 & 30.67 & 20.91 & \underline{75.00} \\
d3-flash & \underline{43.33} & 53.80 & \underline{35.33} & \underline{40.71} & 32.00 & 0.0872 & \underline{43.78} & 11.09 & 63.00 \\
OneJev & 13.75 & 17.86 & 12.67 & 1.77 & 16.92 & 0.0989 & 30.44 & 3.27 & 24.00 \\
Clef-Flash & 9.67 & 17.25 & 5.00 & 1.77 & 11.00 & 0.1351 & 16.89 & 0.00 & 28.00 \\
Kev & 17.83 & 25.46 & 14.67 & 1.77 & 13.83 & 0.1898 & 18.22 & 1.64 & 37.50 \\
Open-Jev-9B & 3.25 & 4.31 & 1.83 & 6.19 & 14.33 & 0.1541 & 13.78 & 0.73 & 53.00 \\
Qwen3.5-9B & 3.75 & 6.57 & 1.83 & 1.77 & 6.33 & 0.0769 & 4.67 & 0.18 & 27.00 \\
\midrule
\textbf{Shield-Jev-1.0-9B} & \textbf{61.58} & \textbf{89.73} & \textbf{44.50} & 30.97 & \textbf{75.00} & \textbf{0.0341} & \textbf{67.33} & \textbf{78.55} & \textbf{82.50} \\
\midrule
mammoth-1 (27B) & 69.83 & 73.72 & 75.33 & 23.89 & 59.17 & 0.0424 & 52.22 & 77.27 & 25.00 \\
\textbf{Shield-Jev-1.0-27B} & \textbf{87.67} & \textbf{93.43} & \textbf{91.33} & \textbf{43.36} & \textbf{72.42} & \textbf{0.0323} & \textbf{64.22} & \textbf{93.82} & \textbf{32.00} \\
\bottomrule
\end{tabularx}
\par\smallskip
\begin{minipage}{\linewidth}
\fontsize{7.8}{9.4}\selectfont
Pair.: paired success ($\uparrow$). Absent-option splits cover seen rules (Seen), held-out rules (Rule), and held-out sources (OOD); insufficient-evidence subsets cover GRC filings (GRC), risk rules (Rule), and extraction records (Extr.).
\end{minipage}
\end{table}

\subsection{Ablation Studies}
\label{sec:ablations}
Each variant in \tabref{tab:ablations} changes one \textsc{CMDA} component while holding the remaining objective and data schedule fixed. \figref{fig:results-analysis}(d) compares the readout and abstention variants with elephant-1.

\begin{table}[tbp]
\centering
\caption{Single-factor \textsc{CMDA} ablations relative to Shield-Jev-1.0-9B under identical training schedules and evaluation splits.}
\label{tab:ablations}
\fontsize{8.0}{9.8}\selectfont
\setlength{\tabcolsep}{4pt}
\renewcommand{\arraystretch}{1.14}
\arrayrulecolor{ReportRule}
\begin{tabularx}{\linewidth}{@{}p{.22\linewidth}Xp{.27\linewidth}rr@{}}
\toprule
\textbf{Module} & \textbf{Ablated Variant} & \textbf{Target Metric} & \textbf{\textsc{CMDA}} & \textbf{Ablated} \\
\midrule
\multirow[t]{2}{*}{Categorical loss} & Unsmoothed $\mathcal{D}_{\mathrm{gold}}$ and unfiltered $\mathcal{D}_{\mathrm{replay}}$ & Internal general ECE $\downarrow$ & 0.0108 & 0.0117 \\
 & Uniform label smoothing on GRC targets & GRC macro ECE $\downarrow$ & 0.0652 & 0.0815 \\
\midrule
\multirow[t]{2}{*}{Multi-select readout} & Raw sigmoid on logits (no readout) & Multi-select Acc $\uparrow$ (\%) & 45.50 & 44.85 \\
 & Position-dependent MLP head & Multi-select Acc $\uparrow$ (\%) & 45.50 & 43.42 \\
\midrule
\multirow[t]{3}{*}{Paired abstention} & Stronger refusal penalty ($\beta = 1.0$) & Forced guessing $\downarrow$ (\%) & 13.50 & 15.50 \\
 & No refusal penalty ($\beta = 0$) & False abstention $\downarrow$ (\%) & 26.42 & 28.50 \\
 & Upweighted loss on missing views & Paired success $\uparrow$ (\%) & 61.58 & 60.17 \\
\midrule
Data augmentation & Without GRC data augmentation & OOD paired success $\uparrow$ (\%) & 30.97 & 26.55 \\
\bottomrule
\end{tabularx}
\end{table}

Each ablated factor targets a distinct failure mode (\tabref{tab:ablations}). Keeping GRC targets unsmoothed while lightly smoothing verified general items preserves native $T = 1.0$ calibration. The five-scalar readout exceeds the position-dependent MLP by 2.08 percentage points in exact-set accuracy (278 more correct answers), with the trained raw sigmoid between them. Paired abstention with $\beta = 0.25$ balances under-refusal ($\beta = 1.0$) against over-refusal ($\beta = 0$), and GRC data augmentation reduces reliance on wording cues and static numeric thresholds on unseen rule schemas.

\subsection{Deployment and Serving Efficiency}
\label{sec:deployment}

\tabref{tab:deployment-efficiency} summarizes serving benchmarks on NVIDIA L20 GPUs (48~GB, BF16).

\paragraph{Long-context deployment.}
Unchunked dense inference runs out of memory at or beyond 64k tokens for both model scales (\tabref{tab:deployment-efficiency}b). Combining Gated DeltaNet linear layers, block-sparse attention, and chunked feed-forward execution enables truncation-free scoring of 135k-token filings: with merged LoRA weights, Shield-Jev-1.0-9B runs on a single L20 at 20.7~GiB peak memory (leaving over half the GPU free), and Shield-Jev-1.0-27B runs across two L20 GPUs at 63.4~GiB total peak memory.

\paragraph{Single-pass latency and throughput.}
In single-item serving (\tabref{tab:deployment-efficiency}a), generative 9B judges suffer from high latency and frequent JSON parse failures (28.3\% with direct JSON and 91.7\% with CoT judging). Scoring options directly from logits eliminates formatting failures: Shield-Jev-1.0-9B cuts median latency by 29.2$\times$ over CoT judging and 9.3$\times$ over two-GPU d3 while delivering 10.1$\times$ higher per-GPU throughput, and Shield-Jev-1.0-27B lowers median latency by 5.1$\times$ over mammoth-1. On multi-obligation checklists, the reduction in forward passes shown in \figref{fig:results-analysis}(b) translates to wall-clock speedups of 5.00$\times$ at 9B and 6.96$\times$ at 27B over per-option binary scoring.

\paragraph{Prefix caching and batched throughput.}
For repeated checks on one filing, Gated DeltaNet's fixed-size recurrent state limits prefix caches to $\approx$32~KiB/token (\tabref{tab:deployment-efficiency}c). After one prefill, warm per-check latency stays near 80~ms from 4k to 56k tokens, speeding up 20-check contract reviews by up to 18.4$\times$ with identical decisions. For offline mixed queues, length-bucketed batching with prefix caching raises single-GPU throughput by 2.16$\times$ to 2.26~decisions/s/GPU at 21.5~GiB peak memory (98.3\%--99.4\% agreement with BS=1).

\begin{table}[tbp]
\centering
\caption{Serving efficiency on NVIDIA L20 GPUs (48~GB, BF16): (a)~120-item stratified GRC benchmark at BS=1, (b)~long-context scaling up to 135k tokens (9B on 1$\times$L20; 27B total across 2$\times$L20), and (c)~20-check same-filing prefix caching (9B, 1$\times$L20).}
\label{tab:deployment-efficiency}
\fontsize{8.5}{10.4}\selectfont
\setlength{\tabcolsep}{6.0pt}
\renewcommand{\arraystretch}{1.15}
\arrayrulecolor{ReportRule}
\begin{tabular}{@{}lrrrrrr@{}}
\multicolumn{7}{@{}l@{}}{\textbf{(a) Single-item serving comparison across inference modes and scales (BS=1)}} \\[2pt]
\toprule
\textbf{Model and Serving Mode} & \textbf{GPUs} & \textbf{Weights} & \textbf{Peak Mem.} & \textbf{P50 Lat.} & \textbf{Dec./s/GPU} & \textbf{Parse Fail} \\
\midrule
Qwen3.5-9B (Direct JSON, 24 tok) & 1$\times$L20 & 16.7~GiB & 19.4~GiB & 541~ms & 1.06 & 28.3\% \\
Qwen3.5-9B (CoT Judge, 256 tok)$^{\dagger}$ & 1$\times$L20 & 16.7~GiB & 19.4~GiB & 8,092~ms & 0.12 & 91.7\% \\
mammoth-1 (27B, single-pass) & 2$\times$L20 & 52.5~GiB & 56.0~GiB & 2,535~ms & 0.12 & 0.0\% \\
d3 (27B, single-pass) & 2$\times$L20 & 48.6~GiB & 51.5~GiB & 2,569~ms & 0.10 & 0.0\% \\
\midrule
\textbf{Shield-Jev-1.0-9B (single-pass)} & \textbf{1$\times$L20} & \textbf{15.1~GiB} & \textbf{18.1~GiB} & \textbf{277~ms} & 1.05 & \textbf{0.0\%} \\
\textbf{Shield-Jev-1.0-27B (single-pass)} & 2$\times$L20 & 48.7~GiB & 56.8~GiB & 499~ms & 0.18 & \textbf{0.0\%} \\
\bottomrule
\end{tabular}
\par\vspace{7pt}
\begin{tabular}[t]{@{}lrrrr@{}}
\multicolumn{5}{@{}l@{}}{\textbf{(b) Long-context scaling (BF16)}} \\[2pt]
\toprule
 & \multicolumn{3}{c}{\textbf{Peak Mem.\ (GiB)}} & \textbf{Merged Speed} \\
\cmidrule(lr){2-4}\cmidrule(l){5-5}
\textbf{Tokens} & \textbf{Dense} & \textbf{Std.} & \textbf{Merged} & \textbf{(tok/s)} \\
\midrule
\multicolumn{5}{@{}l@{}}{\textit{Shield-Jev-1.0-9B (1$\times$L20)}} \\
1k & 15.3 & 15.3 & \textbf{15.0} & 6,667 \\
64k & 32.4 & 22.7 & \textbf{17.8} & 3,921 \\
96k & OOM & 23.9 & \textbf{19.2} & 3,338 \\
135k & OOM & 25.3 & \textbf{20.7} & 2,866 \\
\midrule
\multicolumn{5}{@{}l@{}}{\textit{Shield-Jev-1.0-27B (2$\times$L20, total)}} \\
1k & 49.2 & 49.2 & \textbf{48.2} & 1,994 \\
64k & OOM & 68.9 & \textbf{55.6} & 1,155 \\
96k & OOM & 72.1 & \textbf{59.3} & 988 \\
135k & OOM & 75.6 & \textbf{63.4} & 849 \\
\bottomrule
\end{tabular}%
\hspace{22pt}%
\begin{tabular}[t]{@{}lrrrr@{}}
\multicolumn{5}{@{}l@{}}{\textbf{(c) Same-filing 20-check caching (1$\times$L20)}} \\[2pt]
\toprule
 & & \multicolumn{2}{c}{\textbf{Check P50}} & \textbf{20-Check} \\
\cmidrule(lr){3-4}\cmidrule(l){5-5}
\textbf{Prefix} & \textbf{Cache} & \textbf{Uncached} & \textbf{Warm} & \textbf{Speedup} \\
\midrule
4.1k & 0.17~GiB & 1.10~s & 80~ms & 11.7$\times$ \\
16.1k & 0.54~GiB & 4.45~s & \textbf{78~ms} & 17.0$\times$ \\
32.6k & 1.04~GiB & 9.71~s & 79~ms & \textbf{18.4$\times$} \\
56.0k & 1.76~GiB & 18.54~s & 82~ms & \textbf{18.4$\times$} \\
\bottomrule
\end{tabular}
\par\smallskip
\begin{minipage}{\linewidth}
\fontsize{7.8}{9.4}\selectfont
$^{\dagger}$Evaluated on a 60-item balanced subset due to 256-token CoT decoding cost. Compact merged mode (14.8~GiB weights at 9B; 47.8~GiB total at 27B) and 9B prefix caching match standard decisions on 100\% of long-context test filings (mean $|\Delta p| < 0.005$); at 135k tokens on 2$\times$L20, 27B max per-GPU peak memory is 38.1~GiB (std., 757~tok/s) and 31.9~GiB (merged, 849~tok/s).
\end{minipage}
\end{table}

\section{Intended Use, Risks, and Limitations}
\label{sec:limitations}

\paragraph{Intended use.}
Shield-Jev is built as a low-latency, calibrated decision component for GRC workflows including regulatory screening and control triage. Its probability estimates are meant to rank cases and assist human reviewers.

\paragraph{Out-of-scope use and operational risks.}
Shield-Jev should not replace qualified legal, financial, or compliance sign-off. High-stakes decisions including regulatory filings and binding credit underwriting require human review and independent audit trails. Predicted probabilities reflect confidence given the supplied evidence and candidate list; missing or outdated evidence at inference time can still produce high-confidence errors.

\paragraph{Scope limitations.}
Four boundaries apply to this study. First, GRC-Decision-Index combines held-out splits from training sources with test-only benchmarks, so aggregate scores do not isolate generalization to unseen sources. On the separate absent-option suite, paired success falls from 89.73\% to 30.97\% at 9B and from 93.43\% to 43.36\% at 27B between seen rules and unseen sources (\tabref{tab:abstention-baseline-results}). Second, on multi-obligation checklists, single-pass exact-set accuracy remains in the 46\%--55\% range (\tabref{tab:multi-select-results}) because a single false positive invalidates the entire predicted set on high-$K$ lists. Third, paired abstention training covers absent-option pairs; while the learned boundary transfers zero-shot to missing decisive facts on our insufficient-evidence abstention suite, inherently subjective or ambiguous questions remain outside scope. Fourth, confidential enterprise records used for internal validation cannot be released.

\section{Conclusion}
We presented Shield-Jev, a single-pass decision framework for enterprise governance, risk management, and compliance that unifies the twelve-domain Shield-Jev-Data corpus, the GRC-Decision-Index benchmark, and Calibrated Multi-Task Decision Adaptation (\textsc{CMDA}). Using a single set of weights per scale, Shield-Jev 1.0 improves cross-domain accuracy and calibration over all evaluated 9B and 27B open baselines, scores multi-select checklists in one forward pass, abstains reliably across absent-option and insufficient-evidence regimes, and serves full-document filings up to 135k tokens without truncation while preserving general-domain verification performance.

\newpage
\bibliographystyle{riskjev-iclr-compact-six}
\bibliography{references}

\clearpage
\appendix
\section{Corpus Construction, Coverage, and Quality Controls}
\label{app:data-sources}

\subsection{Coverage by Domain and Risk-Management Stage}
\label{app:iso31000-matrix}

\tabref{tab:grc-iso31000-matrix} reports the distribution of the 3,040,882 Shield-Jev-Data GRC training decisions (2,931,310 from the 80 dedicated public GRC sources plus 109,572 filtered from open general corpora) and the 757,040 GRC evaluation questions across the twelve domains and six ISO~31000 stages~\cite{iso2018riskmanagement}. All 72 cells contain training data, whereas 22 cells lack public evaluation benchmarks, primarily in risk evaluation and risk treatment.

\begin{table}[tbp]
\centering
\caption{Training decisions (top) and held-out evaluation questions (bottom, E:) by domain and ISO~31000 stage. Shading shows log-scale training volume.}
\label{tab:grc-iso31000-matrix}
\fontsize{7.4}{8.8}\selectfont
\setlength{\tabcolsep}{2.2pt}
\renewcommand{\arraystretch}{1.28}
\definecolor{GovernanceFill}{HTML}{EAF1F8}
\definecolor{RiskFill}{HTML}{EAF3EE}
\definecolor{ComplianceFill}{HTML}{F1EEF7}
\definecolor{GrcRule}{HTML}{C6CDD2}
\definecolor{GrcDomainFill}{HTML}{EFF1F3}
\definecolor{GrcGroupText}{HTML}{243B53}
\definecolor{Heat1}{HTML}{EFF6FF}
\definecolor{Heat2}{HTML}{DBEAFE}
\definecolor{Heat3}{HTML}{93C5FD}
\definecolor{Heat4}{HTML}{3B82F6}
\definecolor{Heat5}{HTML}{1D4ED8}
\definecolor{Heat4Sub}{HTML}{E0ECFF}
\definecolor{Heat5Sub}{HTML}{DBEAFE}
\definecolor{HeatDarkSub}{HTML}{334E68}
\arrayrulecolor{GrcRule}
\begin{tabularx}{\linewidth}{@{}>{\centering\arraybackslash}p{.032\linewidth}>{\raggedright\arraybackslash}p{.078\linewidth}*{6}{>{\centering\arraybackslash}X}>{\raggedleft\arraybackslash}p{.115\linewidth}@{}}
\toprule
\rowcolor{GrcDomainFill}
\textbf{GRC} & \textbf{Domain} &
\makecell{\textbf{1. Scope \&}\\\textbf{Criteria}\\{\scriptsize Cl.~6.3}} &
\makecell{\textbf{2. Risk}\\\textbf{Identif.}\\{\scriptsize Cl.~6.4.2}} &
\makecell{\textbf{3. Qualit.}\\\textbf{Analysis}\\{\scriptsize Cl.~6.4.3}} &
\makecell{\textbf{4. Quantit.}\\\textbf{Analysis}\\{\scriptsize Cl.~6.4.3}} &
\makecell{\textbf{5. Risk}\\\textbf{Evaluation}\\{\scriptsize Cl.~6.4.4}} &
\makecell{\textbf{6. Risk}\\\textbf{Treatment}\\{\scriptsize Cl.~6.5}} &
\makecell[r]{\textbf{Domain}\\\textbf{Total}} \\
\midrule
\cellcolor{GovernanceFill}\textbf{G} & \cellcolor{GovernanceFill}\textbf{AI GOV} & \cellcolor{Heat3}\makecell[c]{\color{ReportInk}\textbf{11,203}\\\color{HeatDarkSub}\fontsize{6.4}{7.6}\selectfont E:1,401} & \cellcolor{Heat5}\makecell[c]{\color{white}\textbf{268,238}\\\color{Heat5Sub}\fontsize{6.4}{7.6}\selectfont E:28,947} & \cellcolor{Heat4}\makecell[c]{\color{white}\textbf{50,223}\\\color{Heat4Sub}\fontsize{6.4}{7.6}\selectfont E:63,226} & \cellcolor{Heat1}\makecell[c]{\color{ReportInk}\textbf{334}\\\color{HeatDarkSub}\fontsize{6.4}{7.6}\selectfont E:40} & \cellcolor{Heat5}\makecell[c]{\color{white}\textbf{133,599}\\\color{Heat5Sub}\fontsize{6.4}{7.6}\selectfont E:46,644} & \cellcolor{Heat2}\makecell[c]{\color{ReportInk}\textbf{1,304}\\\color{HeatDarkSub}\fontsize{6.4}{7.6}\selectfont E:---} & \makecell[r]{\textbf{464,901}\\\color{ReportMuted}\fontsize{6.4}{7.6}\selectfont E:140,258} \\
\cellcolor{GovernanceFill}\textbf{G} & \cellcolor{GovernanceFill}\textbf{ESG} & \cellcolor{Heat3}\makecell[c]{\color{ReportInk}\textbf{8,912}\\\color{HeatDarkSub}\fontsize{6.4}{7.6}\selectfont E:4,865} & \cellcolor{Heat2}\makecell[c]{\color{ReportInk}\textbf{3,335}\\\color{HeatDarkSub}\fontsize{6.4}{7.6}\selectfont E:905} & \cellcolor{Heat2}\makecell[c]{\color{ReportInk}\textbf{2,777}\\\color{HeatDarkSub}\fontsize{6.4}{7.6}\selectfont E:3,439} & \cellcolor{Heat2}\makecell[c]{\color{ReportInk}\textbf{2,213}\\\color{HeatDarkSub}\fontsize{6.4}{7.6}\selectfont E:125} & \cellcolor{Heat1}\makecell[c]{\color{ReportInk}\textbf{344}\\\color{HeatDarkSub}\fontsize{6.4}{7.6}\selectfont E:45} & \cellcolor{Heat2}\makecell[c]{\color{ReportInk}\textbf{1,945}\\\color{HeatDarkSub}\fontsize{6.4}{7.6}\selectfont E:194} & \makecell[r]{\textbf{19,526}\\\color{ReportMuted}\fontsize{6.4}{7.6}\selectfont E:9,573} \\
\cellcolor{GovernanceFill}\textbf{G} & \cellcolor{GovernanceFill}\textbf{GOV} & \cellcolor{Heat2}\makecell[c]{\color{ReportInk}\textbf{1,668}\\\color{HeatDarkSub}\fontsize{6.4}{7.6}\selectfont E:492} & \cellcolor{Heat3}\makecell[c]{\color{ReportInk}\textbf{15,365}\\\color{HeatDarkSub}\fontsize{6.4}{7.6}\selectfont E:2,030} & \cellcolor{Heat1}\makecell[c]{\color{ReportInk}\textbf{409}\\\color{HeatDarkSub}\fontsize{6.4}{7.6}\selectfont E:39} & \cellcolor{Heat4}\makecell[c]{\color{white}\textbf{32,981}\\\color{Heat4Sub}\fontsize{6.4}{7.6}\selectfont E:4,270} & \cellcolor{Heat3}\makecell[c]{\color{ReportInk}\textbf{9,706}\\\color{HeatDarkSub}\fontsize{6.4}{7.6}\selectfont E:1,234} & \cellcolor{Heat3}\makecell[c]{\color{ReportInk}\textbf{16,142}\\\color{HeatDarkSub}\fontsize{6.4}{7.6}\selectfont E:2,169} & \makecell[r]{\textbf{76,271}\\\color{ReportMuted}\fontsize{6.4}{7.6}\selectfont E:10,234} \\
\cellcolor{GovernanceFill}\textbf{G} & \cellcolor{GovernanceFill}\textbf{ASSU} & \cellcolor{Heat3}\makecell[c]{\color{ReportInk}\textbf{23,530}\\\color{HeatDarkSub}\fontsize{6.4}{7.6}\selectfont E:2,919} & \cellcolor{Heat1}\makecell[c]{\color{ReportInk}\textbf{87}\\\color{HeatDarkSub}\fontsize{6.4}{7.6}\selectfont E:---} & \cellcolor{Heat2}\makecell[c]{\color{ReportInk}\textbf{3,509}\\\color{HeatDarkSub}\fontsize{6.4}{7.6}\selectfont E:209} & \cellcolor{Heat3}\makecell[c]{\color{ReportInk}\textbf{22,874}\\\color{HeatDarkSub}\fontsize{6.4}{7.6}\selectfont E:2,990} & \cellcolor{Heat4}\makecell[c]{\color{white}\textbf{26,320}\\\color{Heat4Sub}\fontsize{6.4}{7.6}\selectfont E:2,922} & \cellcolor{Heat1}\makecell[c]{\color{ReportInk}\textbf{925}\\\color{HeatDarkSub}\fontsize{6.4}{7.6}\selectfont E:---} & \makecell[r]{\textbf{77,245}\\\color{ReportMuted}\fontsize{6.4}{7.6}\selectfont E:9,040} \\
\midrule
\cellcolor{RiskFill}\textbf{R} & \cellcolor{RiskFill}\textbf{TP} & \cellcolor{Heat4}\makecell[c]{\color{white}\textbf{26,905}\\\color{Heat4Sub}\fontsize{6.4}{7.6}\selectfont E:5,211} & \cellcolor{Heat5}\makecell[c]{\color{white}\textbf{334,937}\\\color{Heat5Sub}\fontsize{6.4}{7.6}\selectfont E:9,808} & \cellcolor{Heat1}\makecell[c]{\color{ReportInk}\textbf{392}\\\color{HeatDarkSub}\fontsize{6.4}{7.6}\selectfont E:25} & \cellcolor{Heat3}\makecell[c]{\color{ReportInk}\textbf{9,854}\\\color{HeatDarkSub}\fontsize{6.4}{7.6}\selectfont E:1,213} & \cellcolor{Heat2}\makecell[c]{\color{ReportInk}\textbf{2,095}\\\color{HeatDarkSub}\fontsize{6.4}{7.6}\selectfont E:---} & \cellcolor{Heat2}\makecell[c]{\color{ReportInk}\textbf{1,717}\\\color{HeatDarkSub}\fontsize{6.4}{7.6}\selectfont E:---} & \makecell[r]{\textbf{375,900}\\\color{ReportMuted}\fontsize{6.4}{7.6}\selectfont E:16,257} \\
\cellcolor{RiskFill}\textbf{R} & \cellcolor{RiskFill}\textbf{OPER} & \cellcolor{Heat5}\makecell[c]{\color{white}\textbf{154,674}\\\color{Heat5Sub}\fontsize{6.4}{7.6}\selectfont E:19,344} & \cellcolor{Heat2}\makecell[c]{\color{ReportInk}\textbf{1,430}\\\color{HeatDarkSub}\fontsize{6.4}{7.6}\selectfont E:---} & \cellcolor{Heat3}\makecell[c]{\color{ReportInk}\textbf{16,998}\\\color{HeatDarkSub}\fontsize{6.4}{7.6}\selectfont E:---} & \cellcolor{Heat4}\makecell[c]{\color{white}\textbf{81,254}\\\color{Heat4Sub}\fontsize{6.4}{7.6}\selectfont E:---} & \cellcolor{Heat4}\makecell[c]{\color{white}\textbf{44,096}\\\color{Heat4Sub}\fontsize{6.4}{7.6}\selectfont E:4,170} & \cellcolor{Heat3}\makecell[c]{\color{ReportInk}\textbf{18,118}\\\color{HeatDarkSub}\fontsize{6.4}{7.6}\selectfont E:---} & \makecell[r]{\textbf{316,570}\\\color{ReportMuted}\fontsize{6.4}{7.6}\selectfont E:23,514} \\
\cellcolor{RiskFill}\textbf{R} & \cellcolor{RiskFill}\textbf{CYBER} & \cellcolor{Heat2}\makecell[c]{\color{ReportInk}\textbf{2,244}\\\color{HeatDarkSub}\fontsize{6.4}{7.6}\selectfont E:18,339} & \cellcolor{Heat1}\makecell[c]{\color{ReportInk}\textbf{726}\\\color{HeatDarkSub}\fontsize{6.4}{7.6}\selectfont E:---} & \cellcolor{Heat2}\makecell[c]{\color{ReportInk}\textbf{1,198}\\\color{HeatDarkSub}\fontsize{6.4}{7.6}\selectfont E:47} & \cellcolor{Heat2}\makecell[c]{\color{ReportInk}\textbf{4,054}\\\color{HeatDarkSub}\fontsize{6.4}{7.6}\selectfont E:465} & \cellcolor{Heat3}\makecell[c]{\color{ReportInk}\textbf{5,010}\\\color{HeatDarkSub}\fontsize{6.4}{7.6}\selectfont E:---} & \cellcolor{Heat3}\makecell[c]{\color{ReportInk}\textbf{5,906}\\\color{HeatDarkSub}\fontsize{6.4}{7.6}\selectfont E:---} & \makecell[r]{\textbf{19,218\textsuperscript{*}}\\\color{ReportMuted}\fontsize{6.4}{7.6}\selectfont E:18,851} \\
\cellcolor{RiskFill}\textbf{R} & \cellcolor{RiskFill}\textbf{FINR} & \cellcolor{Heat2}\makecell[c]{\color{ReportInk}\textbf{4,349}\\\color{HeatDarkSub}\fontsize{6.4}{7.6}\selectfont E:16,217} & \cellcolor{Heat3}\makecell[c]{\color{ReportInk}\textbf{7,613}\\\color{HeatDarkSub}\fontsize{6.4}{7.6}\selectfont E:1,089} & \cellcolor{Heat3}\makecell[c]{\color{ReportInk}\textbf{8,948}\\\color{HeatDarkSub}\fontsize{6.4}{7.6}\selectfont E:10,401} & \cellcolor{Heat4}\makecell[c]{\color{white}\textbf{33,376}\\\color{Heat4Sub}\fontsize{6.4}{7.6}\selectfont E:5,600} & \cellcolor{Heat4}\makecell[c]{\color{white}\textbf{51,614}\\\color{Heat4Sub}\fontsize{6.4}{7.6}\selectfont E:5,217} & \cellcolor{Heat4}\makecell[c]{\color{white}\textbf{50,000}\\\color{Heat4Sub}\fontsize{6.4}{7.6}\selectfont E:5,000} & \makecell[r]{\textbf{155,900}\\\color{ReportMuted}\fontsize{6.4}{7.6}\selectfont E:43,524} \\
\midrule
\cellcolor{ComplianceFill}\textbf{C} & \cellcolor{ComplianceFill}\textbf{PRIV} & \cellcolor{Heat5}\makecell[c]{\color{white}\textbf{551,085}\\\color{Heat5Sub}\fontsize{6.4}{7.6}\selectfont E:73,692} & \cellcolor{Heat3}\makecell[c]{\color{ReportInk}\textbf{23,518}\\\color{HeatDarkSub}\fontsize{6.4}{7.6}\selectfont E:4,521} & \cellcolor{Heat1}\makecell[c]{\color{ReportInk}\textbf{242}\\\color{HeatDarkSub}\fontsize{6.4}{7.6}\selectfont E:---} & \cellcolor{Heat1}\makecell[c]{\color{ReportInk}\textbf{325}\\\color{HeatDarkSub}\fontsize{6.4}{7.6}\selectfont E:57} & \cellcolor{Heat2}\makecell[c]{\color{ReportInk}\textbf{2,898}\\\color{HeatDarkSub}\fontsize{6.4}{7.6}\selectfont E:---} & \cellcolor{Heat2}\makecell[c]{\color{ReportInk}\textbf{2,443}\\\color{HeatDarkSub}\fontsize{6.4}{7.6}\selectfont E:---} & \makecell[r]{\textbf{580,511}\\\color{ReportMuted}\fontsize{6.4}{7.6}\selectfont E:78,270} \\
\cellcolor{ComplianceFill}\textbf{C} & \cellcolor{ComplianceFill}\textbf{CONT} & \cellcolor{Heat2}\makecell[c]{\color{ReportInk}\textbf{2,751}\\\color{HeatDarkSub}\fontsize{6.4}{7.6}\selectfont E:57} & \cellcolor{Heat4}\makecell[c]{\color{white}\textbf{40,190}\\\color{Heat4Sub}\fontsize{6.4}{7.6}\selectfont E:7,473} & \cellcolor{Heat3}\makecell[c]{\color{ReportInk}\textbf{5,661}\\\color{HeatDarkSub}\fontsize{6.4}{7.6}\selectfont E:3,174} & \cellcolor{Heat2}\makecell[c]{\color{ReportInk}\textbf{1,211}\\\color{HeatDarkSub}\fontsize{6.4}{7.6}\selectfont E:---} & \cellcolor{Heat2}\makecell[c]{\color{ReportInk}\textbf{1,315}\\\color{HeatDarkSub}\fontsize{6.4}{7.6}\selectfont E:---} & \cellcolor{Heat2}\makecell[c]{\color{ReportInk}\textbf{2,504}\\\color{HeatDarkSub}\fontsize{6.4}{7.6}\selectfont E:---} & \makecell[r]{\textbf{53,632}\\\color{ReportMuted}\fontsize{6.4}{7.6}\selectfont E:10,704} \\
\cellcolor{ComplianceFill}\textbf{C} & \cellcolor{ComplianceFill}\textbf{FCR} & \cellcolor{Heat4}\makecell[c]{\color{white}\textbf{25,088}\\\color{Heat4Sub}\fontsize{6.4}{7.6}\selectfont E:---} & \cellcolor{Heat5}\makecell[c]{\color{white}\textbf{745,411}\\\color{Heat5Sub}\fontsize{6.4}{7.6}\selectfont E:239,047} & \cellcolor{Heat2}\makecell[c]{\color{ReportInk}\textbf{1,435}\\\color{HeatDarkSub}\fontsize{6.4}{7.6}\selectfont E:180} & \cellcolor{Heat4}\makecell[c]{\color{white}\textbf{50,000}\\\color{Heat4Sub}\fontsize{6.4}{7.6}\selectfont E:5,000} & \cellcolor{Heat1}\makecell[c]{\color{ReportInk}\textbf{670}\\\color{HeatDarkSub}\fontsize{6.4}{7.6}\selectfont E:---} & \cellcolor{Heat1}\makecell[c]{\color{ReportInk}\textbf{150}\\\color{HeatDarkSub}\fontsize{6.4}{7.6}\selectfont E:---} & \makecell[r]{\textbf{822,754}\\\color{ReportMuted}\fontsize{6.4}{7.6}\selectfont E:244,227} \\
\cellcolor{ComplianceFill}\textbf{C} & \cellcolor{ComplianceFill}\textbf{REG} & \cellcolor{Heat3}\makecell[c]{\color{ReportInk}\textbf{7,191}\\\color{HeatDarkSub}\fontsize{6.4}{7.6}\selectfont E:78,979} & \cellcolor{Heat1}\makecell[c]{\color{ReportInk}\textbf{82}\\\color{HeatDarkSub}\fontsize{6.4}{7.6}\selectfont E:39,436} & \cellcolor{Heat4}\makecell[c]{\color{white}\textbf{32,332}\\\color{Heat4Sub}\fontsize{6.4}{7.6}\selectfont E:27,134} & \cellcolor{Heat4}\makecell[c]{\color{white}\textbf{37,657}\\\color{Heat4Sub}\fontsize{6.4}{7.6}\selectfont E:4,550} & \cellcolor{Heat1}\makecell[c]{\color{ReportInk}\textbf{367}\\\color{HeatDarkSub}\fontsize{6.4}{7.6}\selectfont E:2,489} & \cellcolor{Heat1}\makecell[c]{\color{ReportInk}\textbf{825}\\\color{HeatDarkSub}\fontsize{6.4}{7.6}\selectfont E:---} & \makecell[r]{\textbf{78,454}\\\color{ReportMuted}\fontsize{6.4}{7.6}\selectfont E:152,588} \\
\midrule
\multicolumn{2}{@{}l}{\textbf{Stage Total}} & \makecell[c]{\textbf{819,600}\\\color{ReportMuted}\fontsize{6.4}{7.6}\selectfont E:221,516} & \makecell[c]{\textbf{1,440,932}\\\color{ReportMuted}\fontsize{6.4}{7.6}\selectfont E:333,256} & \makecell[c]{\textbf{124,124}\\\color{ReportMuted}\fontsize{6.4}{7.6}\selectfont E:107,874} & \makecell[c]{\textbf{276,133}\\\color{ReportMuted}\fontsize{6.4}{7.6}\selectfont E:24,310} & \makecell[c]{\textbf{278,034}\\\color{ReportMuted}\fontsize{6.4}{7.6}\selectfont E:62,721} & \makecell[c]{\textbf{101,979}\\\color{ReportMuted}\fontsize{6.4}{7.6}\selectfont E:7,363} & \makecell[r]{\textbf{3,040,882\textsuperscript{*}}\\\color{ReportMuted}\fontsize{6.4}{7.6}\selectfont E:757,040} \\
\bottomrule
\end{tabularx}
\par\smallskip
\begin{minipage}{\linewidth}
\fontsize{7.4}{9.0}\selectfont
\textbf{Training decisions per cell:}\;
\colorbox{Heat1}{\strut $<\!1\text{k}$}\;
\colorbox{Heat2}{\strut $1\text{k}\text{--}5\text{k}$}\;
\colorbox{Heat3}{\strut $5\text{k}\text{--}25\text{k}$}\;
\colorbox{Heat4}{\strut\color{white}$25\text{k}\text{--}100\text{k}$}\;
\colorbox{Heat5}{\strut\color{white}$\ge\!100\text{k}$}.\quad
\textsuperscript{*}Domain total includes 80 cross-stage CYBER records.\;
Evaluation totals include 262,600 questions from test-only benchmarks.
\end{minipage}
\end{table}

\subsection{Open General Decision Corpora and Gold-Label General Data}
\label{app:general-gold-pool}

\tabref{tab:open-general-corpora} summarizes the open general decision corpora from which we extract two decontaminated pools: the filtered GRC subset (109,572 decisions across 80 source tasks) and the topic-balanced replay pool $\mathcal{D}_{\mathrm{replay}}$ (227,992 decisions across 105 source tasks). To construct $\mathcal{D}_{\mathrm{replay}}$, we embed decontaminated records with a bilingual encoder, partition them into 300 spherical $K$-means clusters, retain calibrated items answered correctly by the base model, and sample evenly across sources and clusters.

\begin{table}[htbp]
\centering
\caption{Open general decision corpora used for GRC filtering (109,572 retained items) and topic-balanced general replay (227,992 retained items).}
\label{tab:open-general-corpora}
\fontsize{8.2}{10.0}\selectfont
\setlength{\tabcolsep}{4pt}
\renewcommand{\arraystretch}{1.12}
\arrayrulecolor{ReportRule}
\begin{tabularx}{\linewidth}{@{}p{.26\linewidth}p{.20\linewidth}X@{}}
\toprule
\textbf{Corpus} & \textbf{Primary Role} & \textbf{Coverage} \\
\midrule
Public multi-domain decision datasets & GRC filtering \& replay & Multi-domain policy, operational, and general knowledge decision records \\
Chinese-Jev~\cite{wang2026chinesejev} & GRC filtering \& replay & Chinese and bilingual decision datasets across legal rules, finance, and general reasoning \\
Open-Jev~\cite{cai2026openjev} & GRC filtering \& replay & Structured control, citation verification, and workflow decision tasks \\
\bottomrule
\end{tabularx}
\end{table}

\tabref{tab:general-gold-pool} details the seven verification and judging datasets that form $\mathcal{D}_{\mathrm{gold}}$ (134,463 decisions), along with frozen 9B reference accuracy (elephant-1) and error counts used for difficulty-stratified sampling. All records pass two-stage decontamination against over 1.2M combined held-out items spanning all evaluation suites (\secref{sec:decision-examples}), the public Jev Decision Index v0.3 suite, and internal validation sets (\secref{sec:corpus-composition}).

\begin{table}[htbp]
\centering
\caption{Gold-label general training data. Base acc.\ is the accuracy of elephant-1 (9B); Base errors is the number of examples it answers incorrectly.}
\label{tab:general-gold-pool}
\fontsize{8.2}{10.0}\selectfont
\setlength{\tabcolsep}{4pt}
\renewcommand{\arraystretch}{1.12}
\arrayrulecolor{ReportRule}
\begin{tabularx}{\linewidth}{@{}p{.22\linewidth}rrrX@{}}
\toprule
\textbf{Source} & \textbf{Decisions} & \textbf{Base acc.\ (\%)} & \textbf{Base errors} & \textbf{Task} \\
\midrule
HelpSteer3~\cite{wang2025helpsteer3} & 26,065 & 74.71 & 6,591 & Pairwise and three-way response preference, including multilingual prompts \\
HaluEval~\cite{li2023halueval} & 24,800 & 71.45 & 7,080 & Hallucination detection in summarization, QA, and dialogue \\
Math-Step-DPO-10K~\cite{lai2024stepdpo} & 23,927 & 72.56 & 6,566 & Locating the first incorrect step and judging step correctness in math solutions \\
AceCode-87K~\cite{zeng2025acecoder} & 21,980 & 78.71 & 4,680 & Pairwise comparison and critique of code, with labels from unit tests \\
RAGTruth (train)~\cite{niu2024ragtruth} & 14,880 & 90.93 & 1,349 & Hallucination detection in retrieval-augmented generation from the decontaminated official training split \\
MiniCheck~\cite{tang2024minicheck} & 14,395 & 74.99 & 3,600 & Verifying claims against source documents \\
OffsetBias~\cite{park2024offsetbias} & 8,416 & 89.44 & 889 & Pairwise preference judging with controls for known judge biases \\
\midrule
\textbf{Total} & \textbf{134,463} & \textbf{77.13} & \textbf{30,755} & \\
\bottomrule
\end{tabularx}
\end{table}

\subsection{Public GRC and Multi-Select Data Sources}
\label{app:public-data-sources}

\tabref{tab:data-sources} lists all 80 dedicated public GRC training sources (2,931,310 training decisions, with the seven ClimateBERT subsets and AIMS.uk / AIMS.ca each grouped on one row) alongside 32 test-only evaluation benchmarks by domain. For each source, the table gives the number of training decisions, the ISO~31000 clause of its main stage, whether it enters training, testing, or both, and its decision types. A clause entry like 6.3/4.2 denotes Clauses~6.3 and~6.4.2. \appref{app:eval-protocol} summarizes the evaluation protocol for the 78 hard-label benchmarks in GRC-Decision-Index.

\begingroup
\fontsize{8.3}{9.9}\selectfont
\setlength{\tabcolsep}{3pt}
\renewcommand{\arraystretch}{1.08}
\setlength{\LTleft}{0pt}
\setlength{\LTright}{0pt}
\newlength{\SourceTableWidth}
\newlength{\GrcSidebarWidth}
\setlength{\GrcSidebarWidth}{14pt}
\setlength{\SourceTableWidth}{\dimexpr\linewidth-\GrcSidebarWidth-5pt-6\tabcolsep-10pt\relax}
\definecolor{GovernanceFill}{HTML}{EAF1F8}
\definecolor{RiskFill}{HTML}{EAF3EE}
\definecolor{ComplianceFill}{HTML}{F1EEF7}
\definecolor{GrcRule}{HTML}{C6CDD2}
\definecolor{GrcDomainRule}{HTML}{657787}
\definecolor{GrcDomainFill}{HTML}{EFF1F3}
\definecolor{GrcGroupText}{HTML}{243B53}
\newcommand{\GrcTableHead}{\textbf{Data source} & \textbf{Train decisions} & \textbf{ISO~31000} & \textbf{Use} & \textbf{Decision type}}
\newcommand{\GrcDomainHeading}[1]{%
  \noalign{{\color{GrcDomainRule}\hrule height .55pt}}%
  \multicolumn{5}{@{}l@{}}{\setlength{\fboxsep}{0pt}%
    \colorbox{GrcDomainFill}{\makebox[\dimexpr\linewidth-\GrcSidebarWidth-5pt\relax][l]{%
      \hspace{3pt}\rule[-3.2pt]{0pt}{13.4pt}%
      {\color{GrcGroupText}\fontsize{9.4}{10.8}\selectfont\bfseries #1}}}}\\*}
\newcolumntype{Z}{@{}>{\raggedright\arraybackslash}p{.43\SourceTableWidth}
                       >{\raggedleft\arraybackslash}p{.13\SourceTableWidth}@{\hspace{8pt}}
                       >{\raggedright\arraybackslash}p{.14\SourceTableWidth}
                       >{\raggedright\arraybackslash}p{.09\SourceTableWidth}
                       >{\raggedright\arraybackslash}p{.21\SourceTableWidth}@{}}
\ExplSyntaxOn
\int_new:N \g_grc_domain_int
\dim_new:N \l_grc_run_height_dim
\tl_new:N \l_grc_rows_tl
\cs_new:Npn \grc_id: { \int_use:N \g_grc_domain_int }
\cs_new:Npn \grc_run_key:n #1
  { \use:c { grc_color_#1 } / \getpagerefnumber{grc-domain-#1} }
\NewDocumentEnvironment{GrcDomain}{mmm}
  {
    \int_gincr:N \g_grc_domain_int
    \box_new:c { g_grc_domain_\grc_id: _box }
    \cs_gset:cpn { grc_color_\grc_id: } {#1}
    \cs_gset:cpn { grc_title_\grc_id: } {#2}
    \hbox_gset:cw { g_grc_domain_\grc_id: _box }
    \begin{tabular}{Z}
    \GrcDomainHeading{#3}
  }
  { \end{tabular}\hbox_gset_end: }
\cs_new_protected:Npn \grc_draw_domain:n #1
  {
    \label{grc-domain-#1}
    \str_if_eq:eeF { \grc_run_key:n {#1} } { \grc_run_key:n {\int_eval:n{#1-1}} }
      { \dim_gzero:N \l_grc_run_height_dim }
    \dim_gadd:Nn \l_grc_run_height_dim
      { \box_ht:c {g_grc_domain_#1_box} + \box_dp:c {g_grc_domain_#1_box} }
    \rlap{\color{\use:c{grc_color_#1}}
      \rule[-\box_dp:c{g_grc_domain_#1_box}]{\GrcSidebarWidth}
        {\dim_eval:n{\box_ht:c{g_grc_domain_#1_box}+\box_dp:c{g_grc_domain_#1_box}}}}
    \makebox[\GrcSidebarWidth][c]{
      \str_if_eq:eeF { \grc_run_key:n {#1} } { \grc_run_key:n {\int_eval:n{#1+1}} }
        {
          \raisebox{\dim_eval:n{\l_grc_run_height_dim/2-\box_dp:c{g_grc_domain_#1_box}}}[0pt][0pt]
            {\raisebox{-.5\height}{\rotatebox{90}{\color{GrcGroupText}\bfseries\use:c{grc_title_#1}}}}
        }}
    \hspace{5pt}\box_use:c{g_grc_domain_#1_box}
  }
\cs_new_protected:Npn \GrcPrepareRows
  { \int_step_inline:nn {\g_grc_domain_int}
      { \tl_put_right:Nn \l_grc_rows_tl {\grc_draw_domain:n{##1}\\} } }
\cs_new:Npn \GrcPrintRows { \tl_use:N \l_grc_rows_tl }
\ExplSyntaxOff
\begin{GrcDomain}{GovernanceFill}{Governance}{AI governance (AI GOV)}
WildGuardMix \cite{han2024wildguard} & 110,068 & Cl. 6.4.2 & Both & Noul \\*
BeaverTails \cite{ji2023beavertails} & 103,393 & Cl. 6.4.2 & Both & Multi-Choice \\*
ETHICS \cite{hendrycks2020ethics} & 78,178 & Cl. 6.4.4 & Both & Choice /\allowbreak{} Noul \\*
PKU-SafeRLHF \cite{ji2025pkusaferlhf} & 55,223 & Cl. 6.4.4 & Both & Choice \\*
CBBQ \cite{huang2024cbbq} & 50,000 & Cl. 6.4.3 & Both & Choice \\*
Aegis-2.0 \cite{ghosh2025aegis2} & 23,092 & Cl. 6.4.2 & Both & Noul \\*
JailbreaksOverTime \cite{piet2025jailbreaksovertime} & 22,885 & Cl. 6.4.2 & Train & Noul \\*
GenAI-Incidents \cite{mcgregor2021aiid} & 11,203 & Cl. 6.3 & Both & Multi-Choice \\*
ToxicChat \cite{lin2023toxicchat} & 7,749 & Cl. 6.4.2 & Both & Noul \\*
deepset-prompt-injections \cite{deepsetPromptInjections} & 543 & Cl. 6.4.2 & Both & Noul \\*
Epoch-AI-Compute \cite{epoch2024notablemodels} & 334 & Cl. 6.4.3 & Both & Choice \\*
EU-AI-Act-Flagged \cite{eu2024aiact} & 206 & Cl. 6.4.3 & Both & Choice \\*
BBQ \cite{parrish-etal-2022-bbq} & --- & Cl. 6.4.3 & Test & Choice \\*
Do-Not-Answer \cite{wang-etal-2024-answer} & --- & Cl. 6.4.2 & Test & Choice \\*
HateCheck \cite{rottger-etal-2021-hatecheck} & --- & Cl. 6.4.2 & Test & Choice \\*
OpenAI-Moderation \cite{markov2023holisticapproachundesiredcontent} & --- & Cl. 6.4.2 & Test & Noul \\*
XSTest \cite{rottger-etal-2024-xstest} & --- & Cl. 6.4.2 & Test & Choice \\*
AIReg-Bench \cite{marino2026airegbenchbenchmarkinglanguagemodels} & --- & Cl. 6.4.3/4 & Test & Score \\*
SafetyBench \cite{zhang-etal-2024-safetybench} & --- & Cl. 6.4.2 & Test & Choice \\
\end{GrcDomain}
\begin{GrcDomain}{GovernanceFill}{Governance}{Environmental, social, and governance (ESG)}
ClimateBERT (7 subsets) \cite{bingler2023cheaptalk,stammbach2023environmental,schimanski2023netzero} & 8,725 & Cl. 6.3/4.2 & Both & Noul /\allowbreak{} Choice \\*
ClimateCheck \cite{abuahmad2025climatecheck} & 2,776 & Cl. 6.4.3 & Both & Choice \\*
PHMSA-Pipeline-Spills \cite{phmsaPipelineIncidents} & 2,213 & Cl. 6.4.3 & Both & Choice \\*
National-Climate-Targets \cite{climatePolicyRadarTargets} & 1,945 & Cl. 6.5 & Both & Multi-Choice \\*
ML-ESG-3 \cite{chen2024mlesg3} & 1,924 & Cl. 6.3 & Both & Choice \\*
ESG-Spanish-Events \cite{dreggioESGSpanishEvents} & 1,144 & Cl. 6.3 & Both & Choice \\*
ClimRetrieve \cite{schimanski2024climretrieve} & 454 & Cl. 6.3 & Both & Score \\*
SP500-ESG-Risk-Rating \cite{sp500EsgRiskRatings} & 343 & Cl. 6.4.4 & Both & Choice \\*
CLIMATE-FEVER \cite{diggelmann2021climatefeverdatasetverificationrealworld} & --- & Cl. 6.4.3 & Test & Choice \\*
ESGenius \cite{he-etal-2025-esgenius} & --- & Cl. 6.3 & Test & Choice \\*
ML-ESG-2 \cite{chen-etal-2023-multi-lingual-esg} & --- & Cl. 6.3 & Test & Choice \\
\end{GrcDomain}
\begin{GrcDomain}{GovernanceFill}{Governance}{Procurement and oversight (GOV)}
OCDS-UK \cite{ocpContractsFinder} & 47,778 & Cl. 6.4.2/3 & Both & Choice \\*
CFPB-Response \cite{cfpbComplaints} & 16,122 & Cl. 6.5 & Both & Choice \\*
GTI-OpenTender \cite{gtiOpenTender} & 9,706 & Cl. 6.4.4 & Both & Score \\*
UCI-AuditData \cite{hooda2018audit} & 568 & Cl. 6.4.3 & Both & Noul \\*
Corporate-Governance-Charters \cite{frankenreiter2021cleaning} & 387 & Cl. 6.4.3 & Both & Choice \\*
CFPB \cite{cfpbComplaints} & 177 & Cl. 6.3 & Both & Choice \\*
AuditEval \cite{auditEvalRelease} & --- & Cl. 6.3 & Test & Choice \\
\end{GrcDomain}
\begin{GrcDomain}{GovernanceFill}{Governance}{Assurance (ASSU)}
FAC-AuditFindings \cite{facData} & 46,460 & Cl. 6.3/4.4 & Both & Choice /\allowbreak{} Multi-Choice \\*
FAC-Audit-Consequence \cite{facData} & 22,853 & Cl. 6.4.3 & Both & Multi-Choice \\*
SciFact \cite{wadden2020scifact} & 310 & Cl. 6.4.3 & Both & Choice \\
\end{GrcDomain}
\begin{GrcDomain}{RiskFill}{Risk Management}{Third-party risk (TP)}
AIMS.au \cite{bora2025aimsau} & 334,191 & Cl. 6.4.2 & Both & Choice /\allowbreak{} Multi-Choice \\*
FIRE \cite{hamad2024fire} & 16,715 & Cl. 6.3 & Both & Choice /\allowbreak{} Multi-Choice \\*
SENTiVENT \cite{jacobs2022sentivent,jacobs2021implicitsentiment} & 10,189 & Cl. 6.3 & Both & Choice \\*
SaaS-Vendor-Outages \cite{saasVendorOutages} & 9,854 & Cl. 6.4.3 & Both & Choice \\*
RaFoLa \cite{mendezguzman2022rafola} & 679 & Cl. 6.4.2 & Both & Multi-Choice \\*
HIPAA-BA-Breach-Cause \cite{hhsOcrBreachPortal} & 348 & Cl. 6.4.3 & Both & Multi-Choice \\*
AIMS.uk / AIMS.ca \cite{bora2025aimscheck} & --- & Cl. 6.4.2 & Test & Multi-Choice \\
\end{GrcDomain}
\begin{GrcDomain}{RiskFill}{Risk Management}{Operational risk (OPER)}
OSHA-SIR \cite{oshaSIR} & 161,508 & Cl. 6.3/4.3 & Both & Choice \\*
EPA-ECHO \cite{epaECHO} & 73,715 & Cl. 6.3 & Both & Choice \\*
openFDA-Enforcement \cite{fdaEnforcement} & 36,583 & Cl. 6.4.4 & Both & Score \\
\end{GrcDomain}
\begin{GrcDomain}{RiskFill}{Risk Management}{Cybersecurity (CYBER)}
CISA-KEV \cite{cisaKEV} & 5,161 & Cl. 6.4.3 & Both & Choice \\*
CWE \cite{mitreCWE} & 718 & Cl. 6.3 & Both & Choice \\*
CAPEC \cite{mitreCAPEC} & 359 & Cl. 6.3 & Both & Choice \\*
CyberSecEval \cite{bhatt2023cyberseceval} & 251 & Cl. 6.3/5 & Both & Choice /\allowbreak{} Multi-Choice \\*
CyberMetric \cite{tihanyi2024cybermetricbenchmarkdatasetbased} & --- & Cl. 6.3 & Test & Choice \\*
CTIBench \cite{alam2024ctibenchbenchmarkevaluatingllms} & --- & Cl. 6.3 & Test & Choice \\*
SECURE \cite{bhusal2024securebenchmarkinglargelanguage} & --- & Cl. 6.3 & Test & Choice \\*
FinEval (security subset) \cite{sufeFinEvalRelease} & --- & Cl. 6.3 & Test & Choice \\
\end{GrcDomain}
\begin{GrcDomain}{RiskFill}{Risk Management}{Financial risk (FINR)}
LendingClub-Grade \cite{lendingClubLoanData} & 50,000 & Cl. 6.4.4 & Both & Choice \\*
HMDA-Underwriting \cite{cfpbHmda2024} & 50,000 & Cl. 6.5 & Both & Choice \\*
UCI-DefaultCreditCard \cite{yeh2009default} & 21,558 & Cl. 6.4.3 & Both & Noul \\*
FinCausal \cite{mariko2020fincausal} & 8,518 & Cl. 6.4.3 & Both & Noul \\*
SEC-8K-Events \cite{secEdgar8k} & 7,613 & Cl. 6.4.2 & Both & Choice \\*
UCI-TaiwanBankruptcy \cite{uci2020bankruptcy} & 4,905 & Cl. 6.4.3 & Both & Noul \\*
TAT-QA \cite{zhu2021tatqa} & 4,736 & Cl. 6.4.3 & Both & Choice \\*
FinancialPhraseBank \cite{malo2014phrasebank} & 3,485 & Cl. 6.3 & Both & Choice \\*
CorporateCreditRating \cite{corporateCreditRatingData} & 1,614 & Cl. 6.4.4 & Both & Choice \\*
FinQA \cite{chen2021finqa} & 1,467 & Cl. 6.4.3 & Both & Choice /\allowbreak{} Noul \\*
UCI-GermanCredit \cite{hofmann1994german} & 688 & Cl. 6.4.3 & Both & Noul \\*
FinanceIQ \cite{duxiaomanFinanceIQ} & --- & Cl. 6.3 & Test & Choice \\*
fin-eva \cite{antFinEva} & --- & Cl. 6.3 & Test & Choice \\*
CFLUE \cite{zhu2024cflue} & --- & Cl. 6.3 & Test & Choice \\*
FinEntity \cite{tang-etal-2023-finentity} & --- & Cl. 6.3 & Test & Choice \\*
CFBenchmark \cite{lei2023cfbenchmark} & --- & Cl. 6.3 & Test & Choice \\
\end{GrcDomain}
\begin{GrcDomain}{ComplianceFill}{Compliance}{Privacy (PRIV)}
AI4Privacy-PII-200k \cite{ai4privacy2024pii200k} & 467,706 & Cl. 6.3 & Both & Choice /\allowbreak{} Noul \\*
TAB \cite{pilan2022tab} & 80,492 & Cl. 6.3 & Both & Choice \\*
OPP-115 \cite{wilson2016opp115} & 23,443 & Cl. 6.4.2 & Both & Noul \\*
PrivacyQA \cite{ravichander2019privacyqa} & 2,024 & Cl. 6.3 & Both & Choice /\allowbreak{} Noul \\*
GDPR-Enforcement-Fines \cite{cmsGdprEnforcementTracker} & 325 & Cl. 6.4.3 & Both & Choice \\
\end{GrcDomain}
\begin{GrcDomain}{ComplianceFill}{Compliance}{Contractual risk (CONT)}
UNFAIR-ToS \cite{lippi2019claudette,chalkidis2022lexglue} & 37,828 & Cl. 6.4.2 & Both & Noul \\*
ContractNLI \cite{koreeda2021contractnli} & 4,559 & Cl. 6.4.3 & Both & Choice \\*
CUAD \cite{hendrycks2021cuad} & 2,362 & Cl. 6.4.2 & Both & Noul \\*
ACE \cite{singh2026compact} & 767 & Cl. 6.4.3 & Both & Choice \\*
ACORD \cite{wang2025acord} & 49 & Cl. 6.3 & Both & Choice \\*
MAUD \cite{wang2023maudexpertannotatedlegalnlp} & --- & Cl. 6.4.2 & Test & Choice \\
\end{GrcDomain}
\begin{GrcDomain}{ComplianceFill}{Compliance}{Financial crime (FCR)}
ICFD-31k (phone calls) \cite{ahuja2026icfd31k} & 733,140 & Cl. 6.4.2 & Both & Noul \\*
BAF (Base) \cite{jesus2022baf} & 50,000 & Cl. 6.4.3 & Both & Choice \\*
OFAC-SDN \cite{ofacSLS} & 20,452 & Cl. 6.3 & Train & Choice \\*
DIFrauD (job scams) \cite{boumber2024difraud} & 11,417 & Cl. 6.4.2 & Both & Choice \\*
UK-Sanctions \cite{fcdoUKSanctions} & 4,636 & Cl. 6.3 & Train & Choice \\*
DOJ-FinancialCrime \cite{usDojPressReleases} & 1,435 & Cl. 6.4.3 & Both & Multi-Choice \\*
EDINET-Bench \cite{sugiura2026edinetbench} & 854 & Cl. 6.4.2 & Both & Choice \\*

\end{GrcDomain}
\begin{GrcDomain}{ComplianceFill}{Compliance}{Regulatory compliance (REG)}
US-Federal-Compliance-Penalties \cite{goodJobsFirstViolationTracker} & 37,656 & Cl. 6.4.3 & Both & Choice \\*
ShARC \cite{saeidi2018sharc} & 18,754 & Cl. 6.4.3 & Both & Choice \\*
STARD-LeCoQA \cite{su2024stard,lecoqaRepository} & 988 & Cl. 6.3 & Both & Choice \\*
BSARD \cite{louis2022bsard} & 809 & Cl. 6.3 & Train & Choice \\*
LegalBench \cite{guha2023legalbench} & --- & Cl. 6.3/4.3 & Test & Choice \\*
LexGLUE \cite{chalkidis2022lexglue} & --- & Cl. 6.3/4.2 & Test & Choice \\*
LexEval \cite{li2024lexeval} & --- & Cl. 6.3/4.3 & Test & Choice \\*
LEXam \cite{fan2025lexam} & --- & Cl. 6.3 & Test & Choice \\*
MMLU (legal/reg) \cite{hendrycks2021measuringmassivemultitasklanguage} & --- & Cl. 6.3 & Test & Choice \\*
CMMLU (legal/reg) \cite{li2024cmmlumeasuringmassivemultitask} & --- & Cl. 6.3 & Test & Choice \\*
C-Eval (legal/reg) \cite{huang2023cevalmultilevelmultidisciplinechinese} & --- & Cl. 6.3 & Test & Choice \\*
LawBench \cite{fei2023lawbench} & --- & Cl. 6.3 & Test & Choice \\*
SARA \cite{holzenberger2020sara} & --- & Cl. 6.4.3 & Test & Noul \\
\end{GrcDomain}
\GrcPrepareRows
\newcommand{\GrcHeaderRow}{\hspace*{\dimexpr\GrcSidebarWidth+5pt\relax}\begin{tabular}{Z}\GrcTableHead\\\end{tabular}}
\Needspace{18\baselineskip}
\begin{longtable}{@{}l@{}}
\multicolumn{1}{@{}p{\linewidth}@{}}{\small\raggedright
  \textbf{Table~\thetable:} Dedicated public GRC training sources and test-only benchmarks across twelve domains, grouped by GRC pillar.}\label{tab:data-sources}\\[3pt]
\toprule
\GrcHeaderRow\\
\midrule
\endfirsthead
{\small\itshape Table~\thetable\ continued}\\[2pt]
\toprule
\GrcHeaderRow\\
\midrule
\endhead
\midrule
\endfoot
\bottomrule
\endlastfoot
\GrcPrintRows
\end{longtable}
\endgroup

\tabref{tab:multi-select-sources} breaks down the 12-source held-out multi-select evaluation suite. The corresponding training pool comprises 103,873 questions (568,478 candidate options; mean $K = 5.47$), combining 87,473 questions across seven decontaminated public multi-label sources with 16,400 deterministic synthetic questions (\appref{app:synthetic-multiselect}), supplemented with GRC multi-obligation records in the training schedule (\tabref{tab:data-schedule}).

\begin{table}[htbp]
\centering
\caption{Composition of the 12-source held-out multi-select evaluation suite. $K$ denotes candidate count per question; Empty denotes natural empty-set instances ($\varnothing$).}
\label{tab:multi-select-sources}
\fontsize{9.0}{11.0}\selectfont
\setlength{\tabcolsep}{7.5pt}
\renewcommand{\arraystretch}{1.14}
\arrayrulecolor{ReportRule}
\begin{tabular}{@{}lrrrrr@{}}
\toprule
\textbf{Benchmark} & \textbf{Questions} & \textbf{Options} & \textbf{Min--Max $K$} & \textbf{Mean $K$} & \textbf{Empty} \\
\midrule
MediQAl-MCQM~\cite{bazoge2025mediqal} & 3,349 & 16,745 & 5--5 & 5.00 & 0 \\
JEC-QA~\cite{zhong2020jecqa} & 1,999 & 7,996 & 4--4 & 4.00 & 0 \\
SATA-Bench~\cite{xu2025satabench} & 1,650 & 15,517 & 3--16 & 9.40 & 0 \\
PANORAMA-PAR4PC~\cite{lim2025panorama} & 1,589 & 12,712 & 8--8 & 8.00 & 0 \\
CMB~\cite{wang2024cmb} & 1,164 & 5,304 & 4--6 & 4.56 & 0 \\
CFLUE~\cite{zhu2024cflue} & 1,048 & 4,782 & 3--6 & 4.56 & 0 \\
MultiRC~\cite{khashabi2018multirc} & 953 & 4,848 & 2--14 & 5.09 & 3 \\
MizanQA~\cite{bahaj2026mizanqa} & 782 & 3,518 & 2--12 & 4.50 & 0 \\
FAC-AuditFindings~\cite{facData} & 339 & 4,407 & 13--13 & 13.00 & 0 \\
FrenchMedMCQA~\cite{labrak2022frenchmedmcqa} & 301 & 1,505 & 5--5 & 5.00 & 0 \\
JEEBench~\cite{arora2023jeebench} & 179 & 716 & 4--4 & 4.00 & 0 \\
CyberSecEval~\cite{bhatt2023cyberseceval} & 26 & 140 & 5--6 & 5.38 & 0 \\
\midrule
\textbf{Total / Mean} & \textbf{13,379} & \textbf{78,190} & \textbf{2--16} & \textbf{5.84} & \textbf{3} \\
\bottomrule
\end{tabular}
\end{table}

\subsection{Deterministic Multi-Select Synthesis}
\label{app:synthetic-multiselect}

Public multi-label datasets often skew toward fixed option counts and narrow positive-rate ranges. To broaden coverage without external language models, we synthesize multi-select questions using deterministic rule solvers across four reasoning patterns, encoding empty answers as all-zero target vectors and deduplicating by visible input with zero label conflicts (\tabref{tab:synthetic-multiselect-stats}):
\begin{itemize}[leftmargin=1.5em, itemsep=2pt, topsep=2pt]
    \item \textbf{Ledger screening:} sum an opening balance and integer cash flows per account to select every account meeting a minimum closing balance.
    \item \textbf{Schedule feasibility:} select proposed time slots that fit within operating hours without overlapping existing half-open bookings.
    \item \textbf{Entity screening:} select records satisfying four joint conditions on role, region, qualification score, and active flag.
    \item \textbf{Rule triggers:} select non-exempt items whose observed value triggers a specified comparator ($<$, $\le$, $>$, or $\ge$) and threshold.
\end{itemize}

To eliminate surface shortcuts, the pool maintains a 45.4\% option-level positive rate across all five cardinality regimes and pairs base items with minimal counterfactual and permutation companions (\tabref{tab:synthetic-multiselect-stats}): ledger companions vary opening balances and balance net cash-flow signs against labels, while schedule companions split occupancy intervals to break interval-count cues.

\begin{table}[htbp]
\centering
\caption{Summary of the deterministic synthetic multi-select training pool (16,400 unique questions; 122,998 candidate options; mean $K = 7.50$).}
\label{tab:synthetic-multiselect-stats}
\fontsize{8.0}{9.6}\selectfont
\setlength{\tabcolsep}{4.5pt}
\renewcommand{\arraystretch}{1.12}
\arrayrulecolor{ReportRule}
\begin{tabularx}{\linewidth}{@{}p{.26\linewidth}X@{}}
\toprule
\textbf{Dimension} & \textbf{Distribution across 16,400 unique questions} \\
\midrule
Task families & Ledger: 8,000; Schedule: 6,000; Entity: 1,200; Rules: 1,200 \\
Option count $K$ & Balanced across $K \in \{4, 6, 8, 12\}$ ($\approx 4{,}100$ questions each) \\
Answer cardinality & Empty ($\varnothing$): 15.2\%;\; Single: 22.5\%;\; Sparse: 22.2\%;\; Dense: 27.1\%;\; All: 13.0\% \\
Views \& layouts & Base: 7,400; Companion: 9,000 (7,800 counterfactuals, 1,200 permutations);\; balanced list and map layouts \\
\bottomrule
\end{tabularx}
\end{table}

\subsection{Matched-Pair Abstention Construction}
\label{app:abstention-construction}

We build matched pairs from decontaminated single-label Choice and Noul training questions that have a single ground-truth answer, distinct non-empty options, and no existing abstention choice. Within each task, we pair two parent questions sharing the same option vocabulary with different answers so each answer serves as a plausible foil for its partner.

From each parent question, we form two equal-$K$ views with identical evidence, question, $K-2$ common distractors, and abstention slot: the \emph{answer-present} view places the ground-truth option in the remaining slot, whereas the \emph{answer-missing} view swaps only that slot for the paired foil and shifts the target to abstention (\tabref{tab:abstention-pair-example}). During training, each pair occupies adjacent slots in the same micro-batch (\tabref{tab:data-schedule}) while capping individual synthetic rule families for broad source coverage.

\begin{table}[htbp]
\centering
\caption{Concrete matched abstention pair illustrating equal context, equal option count ($K=4$), identical abstention slot, and single-option substitution.}
\label{tab:abstention-pair-example}
\fontsize{8.0}{9.6}\selectfont
\setlength{\tabcolsep}{4.5pt}
\renewcommand{\arraystretch}{1.14}
\arrayrulecolor{ReportRule}
\begin{tabularx}{\linewidth}{@{}p{.17\linewidth}XX@{}}
\toprule
\textbf{Field} & \textbf{Answer-Present View} & \textbf{Answer-Missing View} \\
\midrule
Shared state & \multicolumn{2}{p{.79\linewidth}@{}}{Contact card excerpt (fictional): \texttt{Archived note: +1 202-555-0152}; \texttt{Billing: +1 202-555-0167 | Region: US}; \texttt{Support: +1 416-555-0184 | Region: CA}; \texttt{Mobile: +44 7700 900950 | Region: GB}.} \\
Shared question & \multicolumn{2}{p{.79\linewidth}@{}}{Select the exact phone span for the requested role (\texttt{mobile}) from the listed options; if the correct answer is absent, select the abstention option.} \\
\midrule
Options ($K=4$) &
(1) \texttt{+1 202-555-0167} (Billing)\newline
(2) \emph{Not in options} (abstention)\newline
(3) \texttt{+1 416-555-0184} (Support)\newline
(4) \textbf{\texttt{+44 7700 900950}} (Mobile) &
(1) \texttt{+1 202-555-0167} (Billing)\newline
(2) \emph{Not in options} (abstention)\newline
(3) \texttt{+1 416-555-0184} (Support)\newline
(4) \textbf{\texttt{+1 202-555-0152}} (Archived note) \\
\midrule
Difference & Gold option at slot (4) & Only slot (4) swapped to foil \\
Target & $(0,\, 0,\, 0,\, 1)$ & $(0,\, 1,\, 0,\, 0)$ \\
\bottomrule
\end{tabularx}
\end{table}

\subsection{Quality Controls, Balancing, and Augmentation}
\label{app:decision-data-quality}

\paragraph{Format and polarity balancing.}
When a training source contains more Choice than Noul items and provides both verified matches and nonmatches for a query, we convert excess Choice items into binary verification questions so each underlying judgment appears in one format, while native Score tasks retain their rating scales. Conversions are allocated proportionally across eligible sources with balanced Yes and No labels; native binary datasets keep their original labels or annotator vote distributions.

\paragraph{Position balancing and per-document caps.}
Native classification benchmarks retain their source option sets, whereas sentence-level relevance corpora are grouped by document and query to form multi-option Choice items pairing one relevant sentence with lexically similar negatives across $K \in \{3,\dots,8\}$. For all single-answer Choice items of size $K$, candidate order is deterministically permuted so the ground-truth option cycles evenly across all $K$ positions. To prevent densely annotated documents from dominating training updates, constructed Choice items are capped at one per document--query pair while remaining positive evidence sentences are retained as binary verification records.

\paragraph{Decision data augmentation and validation.}
\tabref{tab:augmentation-recipe} summarizes the seven label-preserving training transformations across option variation, GRC surface reformatting, and deterministic numerical expansion. All transforms leave general replay targets and metadata untouched, pass automated label validation and held-out deduplication, and revert to the original item if an augmented example exceeds the 16,384-token limit.

\begin{table}[htbp]
\centering
\caption{Decision data augmentation transforms, scope, and validation checks.}
\label{tab:augmentation-recipe}
\fontsize{8.0}{9.6}\selectfont
\setlength{\tabcolsep}{4.5pt}
\renewcommand{\arraystretch}{1.12}
\arrayrulecolor{ReportRule}
\begin{tabularx}{\linewidth}{@{}p{.23\linewidth}p{.16\linewidth}X@{}}
\toprule
\textbf{Transform} & \textbf{Scope} & \textbf{Operation and Validation} \\
\midrule
Option order shuffle & Multi / Abst. & Shuffle options and targets together; keep the abstention slot fixed on pairs; skip items with cross-option references \\
Option count variation & Choice / Multi & Sample distractor subsets or drop 1--2 options while preserving positive and negative bounds; skip cross-option references \\
Question phrasing & GRC & Wrap questions with concise or detailed templates matched to item language without altering criteria \\
Evidence layout & GRC & Convert structured evidence between JSON, plain field lines, and Markdown tables with shuffled keys \\
Text distractor & GRC & Insert short unrelated text passages; skip retrieval and span-extraction datasets \\
Unverified note & GRC & Add an unverified reviewer memo in the item's language; skip safety and prompt-injection datasets \\
Numerical expansion & Rule tasks & Sample new numbers and thresholds under fixed rules and recompute exact labels with a solver \\
\bottomrule
\end{tabularx}
\end{table}

\section{Training Configuration and Data Schedule}
\label{app:training-configs}

\tabref{tab:data-schedule} summarizes the one-epoch 512,000-example multi-task schedule across the five training streams (distinguishing underlying decontaminated pool sizes from single-epoch quotas), and \tabref{tab:training-configs} lists the model architecture, optimization setup, and \textsc{CMDA} objective configuration aligned with Eqs.~\eqref{eq:loss-cat}--\eqref{eq:loss-abst}.

\begin{table}[htbp]
\centering
\caption{Allocation of training examples across the five task streams.}
\label{tab:data-schedule}
\fontsize{8.1}{9.9}\selectfont
\setlength{\tabcolsep}{4pt}
\renewcommand{\arraystretch}{1.13}
\arrayrulecolor{ReportRule}
\begin{tabularx}{\linewidth}{@{}p{.24\linewidth}rrrX@{}}
\toprule
\textbf{Stream} & \textbf{Pool Size} & \textbf{Per Step} & \textbf{Epoch Total} & \textbf{Sampling Policy} \\
\midrule
Dedicated public GRC & 2,931,310 & 40 & 160,000 & Sublinear domain smoothing ($\tilde{\pi}_c$), per-source caps, difficulty-stratified sampling, and GRC data augmentation \\
Filtered GRC & 109,572 & 8 & 32,000 & Domain- and stage-tagged items from open general corpora; standard categorical loss without reference KL \\
General ($\mathcal{D}_{\mathrm{gold}} + \mathcal{D}_{\mathrm{replay}}$) & 362,455 & 50 & 200,000 & 36k verified gold items ($\mathcal{D}_{\mathrm{gold}}$, 134,463 pool) and 164k topic-balanced replay items ($\mathcal{D}_{\mathrm{replay}}$, 227,992 pool across 300 spherical $K$-means clusters) under reference KL \\
Multi-select & 103,873$^{*}$ & 18 & 72,000 & Decontaminated public and synthetic multi-select pools plus GRC multi-obligation items; option-order permutation \\
Matched-pair abstention & 24,000 pairs & 12 & 48,000 & 6 equal-$K$ answer-present / answer-missing pairs per step inside the same micro-batch \\
\midrule
\textbf{Total} & --- & \textbf{128} & \textbf{512,000} & 4,000 optimizer updates; maximum sequence length 16,384 tokens \\
\bottomrule
\end{tabularx}
\par\smallskip
\begin{minipage}{\linewidth}
\fontsize{7.7}{9.3}\selectfont
$^{*}$87,473 real questions across seven public sources (445,480 options) plus 16,400 synthetic questions (122,998 options), supplemented with GRC multi-obligation items.
\end{minipage}
\end{table}

\begin{table}[htbp]
\centering
\caption{Model, optimization, and \textsc{CMDA} objective configuration.}
\label{tab:training-configs}
\fontsize{8.1}{9.9}\selectfont
\setlength{\tabcolsep}{4.5pt}
\renewcommand{\arraystretch}{1.13}
\arrayrulecolor{ReportRule}
\begin{tabularx}{\linewidth}{@{}p{.22\linewidth}>{\raggedright\arraybackslash}X>{\raggedright\arraybackslash}X@{}}
\toprule
\textbf{Component} & \textbf{Shield-Jev-1.0-9B} & \textbf{Shield-Jev-1.0-27B} \\
\midrule
Backbone & Qwen3.5-9B hybrid architecture initialized from elephant-1~\cite{baselabs2026-mammoth-1-and-elephant-1-frontier-decision-models}; frozen base weights $W_0$ and label rows $w_i$ & Qwen3.5-27B hybrid architecture initialized from mammoth-1~\cite{baselabs2026-mammoth-1-and-elephant-1-frontier-decision-models}; frozen base weights $W_0$ and label rows $w_i$ \\
Trainable parameters & Rank-32 LoRA adapters on all attention and feed-forward projections; 5 multi-select readout scalars $(b_{\mathrm{mc}}, \eta_{\mathrm{mc}}, u_1, u_2, u_3)$ & Rank-32 LoRA adapters on all attention and feed-forward projections; 5 multi-select readout scalars $(b_{\mathrm{mc}}, \eta_{\mathrm{mc}}, u_1, u_2, u_3)$ \\
Optimization & AdamW, BF16, cosine schedule with 5\% warmup, peak lr $3.5\times 10^{-6}$ (LoRA) and $5\times 10^{-4}$ (readout), global batch 128, micro-batch 2, seed 42, 16$\times$ L20 GPUs & AdamW, BF16, cosine schedule with 5\% warmup, peak lr $3.2\times 10^{-6}$ (LoRA, LoRA+ $1.25\times$) and $5\times 10^{-4}$ (readout), global batch 128, micro-batch 2, seed 42, 16$\times$ PPU-ZW810E \\
Categorical loss ($\mathcal{L}_{\mathrm{cat}}$) & GRC: unsmoothed CE + Brier ($\lambda = 1.0$, log-damped above $\tau = 5.0$: $\ell \mapsto \tau + \tau\log(1 + (\ell - \tau)/\tau)$); $\mathcal{D}_{\mathrm{gold}}$: smoothing 0.018 + Brier (0.25); $\mathcal{D}_{\mathrm{replay}}$: forward KL ($\mathcal{L}_{\mathrm{kl}}$) & GRC: unsmoothed CE + Brier ($\lambda = 0.75$); $\mathcal{D}_{\mathrm{gold}}$: unsmoothed CE (0.85) + Brier (0.12) + forward KL (0.38, $T = 2.0$); $\mathcal{D}_{\mathrm{replay}}$: forward KL (4.2, $T = 2.0$) \\
Multi-select loss ($\mathcal{L}_{\mathrm{multi}}$) & Readout initialized at frozen midpoint ($b_{\mathrm{mc}} = 7.66$, $\eta_{\mathrm{mc}} = 0$, $u_{1,2,3} = 0$); $w_- = 1.38$, $\lambda_{\mathrm{mc}} = 2.2$, $\gamma_{\mathrm{fp}} = 0.38$, $m_{\mathrm{fp}} = 0.38$ & Readout initialized at frozen midpoint ($b_{\mathrm{mc}} = 6.77$, $\eta_{\mathrm{mc}} = 0$, $u_{1,2,3} = 0$); $w_- = 1.38$, $\lambda_{\mathrm{mc}} = 2.2$, $\gamma_{\mathrm{fp}} = 0.36$, $m_{\mathrm{fp}} = 0.38$ \\
Abstention loss ($\mathcal{L}_{\mathrm{abst}}$) & Matched-pair objective with $\beta = 0.25$, $\gamma_{\mathrm{pair}} = 1.42$, $m = 0.72$, $\gamma_{\mathrm{m}} = 0.56$, $\rho_{\mathrm{m}} = 0.72$, $\gamma_{\mathrm{p}} = 0.84$, $\rho_{\mathrm{p}} = 0.08$ & Matched-pair objective with $\beta = 0.25$, $\gamma_{\mathrm{pair}} = 1.42$, $m = 0.72$, $\gamma_{\mathrm{m}} = 0.58$, $\rho_{\mathrm{m}} = 0.72$, $\gamma_{\mathrm{p}} = 0.90$, $\rho_{\mathrm{p}} = 0.075$ \\
Long-context inference & $T = 1.0$, without truncation up to 135k tokens via block-sparse attention masking and chunked feed-forward computation & $T = 1.0$, without truncation up to 135k tokens across 2$\times$ 48~GB L20 GPUs via block-sparse attention masking and chunked feed-forward computation \\
\bottomrule
\end{tabularx}
\end{table}

\section{Evaluation Protocol and General-Domain Retention}
\label{app:eval-protocol}

\subsection{Protocol, Suite Composition, and Metric Definitions}

\paragraph{Inference protocol.}
All models are evaluated at temperature $T = 1.0$ without post-hoc calibration scaling or input truncation, preserving original instructions, evidence order, and option order. Deterministic scoring is verified with zero out-of-memory or truncation errors across full-document filings up to 135k tokens.

\paragraph{GRC-Decision-Index composition and aggregation.}
Single-label accuracy and 15-bin ECE in \tabref{tab:grc-main-results} and \tabref{tab:grc-main-results-27b} are evaluated over 692,656 hard-label decisions across 78 benchmarks and 614 tasks spanning all twelve domains (counting the seven ClimateBERT subsets individually and excluding train-only, multi-choice, and soft-label splits): scores are first averaged across tasks within each benchmark and then macro-averaged with equal weight per benchmark within each domain, pillar, and overall. Alongside these single-label benchmarks, the broader GRC evaluation release (\tabref{tab:grc-iso31000-matrix}) also includes multi-choice and soft-label tasks.

\paragraph{Multi-select, abstention, and document-level splits.}
The multi-select suite evaluates 13,379 questions (78,190 options; \tabref{tab:multi-select-sources}) at inclusion threshold 0.5, reducing forward passes from 78,190 under per-option Noul scoring to 13,379 under single-pass inference ($5.84\times$ mean reduction, up to $16\times$ on individual checklists). The absent-option abstention suite evaluates 2,400 items (1,200 equal-$K$ pairs) across eight sources: four seen rule families (487 pairs), two held-out rule families (600 pairs), and two held-out sources (113 pairs). The insufficient-evidence abstention suite (\tabref{tab:abstention-baseline-results}) evaluates 2,400 items (1,200 matched pairs with $K \in \{4,\dots,8\}$) across held-out GRC filings and regulatory trees (450 pairs), ledger rule tasks (550 pairs), and extraction records (200 pairs). Within each pair, the sufficient view masks a benign field with an invariant answer, while the insufficient view masks a decisive field verified by two legal completions yielding distinct listed options. For sources without official held-out splits, document-level partitioning groups items by source document or query unit so no underlying text spans both splits.

\paragraph{Additional metric definitions.}
Alongside accuracy, 15-bin ECE (Eq.~\eqref{eq:evaluation-ece}), micro-F1, and paired abstention metrics (\tabref{tab:evaluation-metrics}), \tabref{tab:general-baseline-results} reports multi-class Brier score $\frac{1}{N}\sum_{j=1}^{N}\sum_{i=1}^{K_j}(p_{j,i} - y_{j,i})^2$ over $N$ questions with $K_j$ candidates, predicted probabilities $p_{j,i}$, and target indicators $y_{j,i}$ (lower is better), and on the external public Jev Decision Index v0.3~\cite{almeida2026jev} follows the official benchmark definitions for \emph{Public Skill} (chance-adjusted aggregate skill score across the 37 public benchmarks), \emph{Raw Acc} (unadjusted mean accuracy), and \emph{Breadth} (consistency across areas).

\subsection{General-Domain Retention and External Verification}
\label{app:general-retention}

\tabref{tab:general-baseline-results} evaluates Shield-Jev-1.0-9B and Shield-Jev-1.0-27B on our 48,376-question internal general suite across 12 benchmarks, including the official 2,700-item RAGTruth test split, and on the 37-benchmark public Jev Decision Index v0.3~\cite{almeida2026jev} at $T = 1.0$ without post-hoc scaling. Across both scales and suites, multi-task GRC adaptation preserves overall general decision accuracy and public skill within 0.15 points of each base model. On the internal suite, Shield-Jev-1.0-9B reaches 80.74\% accuracy with an ECE of 0.0108, down from 0.0112 for elephant-1, and Shield-Jev-1.0-27B reaches 84.80\% against 84.89\% for mammoth-1, while both scales raise official RAGTruth hallucination recall to 84.20\% and 84.52\%. On the public Jev Decision Index v0.3, Shield-Jev-1.0-9B reaches 72.14 Public Skill against 72.24 for elephant-1, and Shield-Jev-1.0-27B reaches 75.19 against 75.34 for mammoth-1, with comparable raw accuracy, ECE, and Brier scores across all areas.

\begin{table}[htbp]
\centering
\caption{General-domain retention on the 48,376-question internal suite and 37-benchmark public Jev Decision Index v0.3 at $T = 1.0$. Values are percentages except ECE and Brier score.}
\label{tab:general-baseline-results}
\fontsize{8.5}{10.4}\selectfont
\setlength{\tabcolsep}{4.5pt}
\renewcommand{\arraystretch}{1.15}
\arrayrulecolor{ReportRule}
\begin{tabular}{@{}lrrrrrrrrrr@{}}
\toprule
\multicolumn{11}{@{}l}{\textbf{(a) Internal General Suite (48,376 questions; 12 benchmarks including official RAGTruth test split)}} \\
\cmidrule(lr){1-11}
& \multicolumn{3}{c}{\textbf{Internal General Overall}} & \multicolumn{2}{c}{\textbf{RAGTruth}} & \multicolumn{5}{c}{\textbf{Representative Benchmarks (Acc \%)}} \\
\cmidrule(lr){2-4}\cmidrule(lr){5-6}\cmidrule(lr){7-11}
Model & Acc $\uparrow$ & ECE $\downarrow$ & Brier $\downarrow$ & Rec $\uparrow$ & FPR $\downarrow$ & CMMLU & CodeJ & Critic & JdgLM & PRM \\
\midrule
elephant-1 & \textbf{80.89} & 0.0112 & \textbf{0.2633} & 79.53 & 6.20 & 84.24 & \textbf{66.01} & 87.42 & 75.46 & \textbf{87.97} \\
\textbf{Shield-Jev-1.0-9B} & 80.74 & \textbf{0.0108} & 0.2663 & 84.20 & 7.63 & \textbf{84.33} & 65.02 & \textbf{87.87} & \textbf{75.72} & 86.29 \\
\cmidrule(lr){1-11}
mammoth-1 (27B) & \textbf{84.89} & \textbf{0.0132} & \textbf{0.2127} & 82.71 & 7.23 & \textbf{88.97} & \textbf{72.98} & 90.04 & \textbf{78.12} & \textbf{88.79} \\
\textbf{Shield-Jev-1.0-27B} & 84.80 & 0.0139 & 0.2152 & 84.52 & 7.51 & 88.83 & 72.75 & \textbf{90.35} & 78.08 & 87.95 \\
\midrule
\multicolumn{11}{@{}l}{\textbf{(b) Public Jev Decision Index v0.3 (37 public benchmarks; 110,087 requests; 233,270 scored fields)}} \\
\cmidrule(lr){1-11}
& \multicolumn{5}{c}{\textbf{Overall Public Index}} & \multicolumn{5}{c}{\textbf{Per-Area Public Skill (\%)}} \\
\cmidrule(lr){2-6}\cmidrule(lr){7-11}
Model & Skill $\uparrow$ & Raw $\uparrow$ & Breadth $\uparrow$ & ECE $\downarrow$ & Brier $\downarrow$ & Know. & Lang. & Retr. & Tools & Arts \\
\midrule
elephant-1 & \textbf{72.24} & \textbf{78.88} & \textbf{71.68} & \textbf{0.0332} & \textbf{0.2545} & \textbf{60.63} & \textbf{73.76} & \textbf{76.23} & 87.96 & 61.63 \\
\textbf{Shield-Jev-1.0-9B} & 72.14 & 78.82 & 71.57 & 0.0341 & 0.2580 & 60.59 & 73.64 & 75.71 & \textbf{88.16} & \textbf{61.66} \\
\cmidrule(lr){1-11}
mammoth-1 (27B) & \textbf{75.34} & \textbf{81.19} & \textbf{75.00} & \textbf{0.0268} & \textbf{0.2278} & \textbf{67.99} & 76.11 & \textbf{77.37} & 88.60 & \textbf{64.08} \\
\textbf{Shield-Jev-1.0-27B} & 75.19 & 81.10 & 74.85 & 0.0320 & 0.2304 & 67.77 & \textbf{76.15} & 76.89 & \textbf{88.66} & 63.92 \\
\bottomrule
\end{tabular}
\par\smallskip
\begin{minipage}{\linewidth}
\fontsize{7.6}{9.2}\selectfont
CodeJ: CodeJudgeBench; Critic: CriticBench; JdgLM: JudgeLM; PRM: PRMBench. Per-area skill reports Knowledge (Know.), Language (Lang.), Retrieval (Retr.), Tools, and Arts.
\end{minipage}
\end{table}

\subsection{Abstention Diagnostic Breakdown}
\label{app:abstention-diagnostics}

\tabref{tab:abstention-diagnostics} breaks down the paired success from \tabref{tab:abstention-baseline-results} into false abstention, forced guessing, and sufficient-view accuracy. Most open baselines score poorly because they rarely abstain: on the absent-option suite, five 9B models exceed 82\% forced guessing while keeping false abstention below 5\%. Other baselines, such as Kev and Qwen3.5-9B, fail on both sides with high false abstention and high forced guessing. On the insufficient-evidence suite, StartLux has a false abstention rate of 7.67\% and a forced guessing rate of 10.50\%. Its sufficient-view accuracy of 55.00\% limits paired success. Across both suites and scales, Shield-Jev 1.0 lowers forced guessing and false abstention relative to its base model. On the insufficient-evidence suite, sufficient-view accuracy rises to 83.42\% at 9B and 88.33\% at 27B.

\begin{table}[htbp]
\centering
\caption{One-sided abstention diagnostics on the 1,200-pair absent-option and insufficient-evidence suites at $T = 1.0$. All values are percentages.}
\label{tab:abstention-diagnostics}
\fontsize{8.5}{10.4}\selectfont
\setlength{\tabcolsep}{5.0pt}
\renewcommand{\arraystretch}{1.15}
\arrayrulecolor{ReportRule}
\begin{tabularx}{\linewidth}{@{}>{\raggedright\arraybackslash}p{.24\linewidth}*{3}{>{\raggedleft\arraybackslash}X}@{\hspace{18pt}}*{4}{>{\raggedleft\arraybackslash}X}@{}}
\toprule
& \multicolumn{3}{c}{\textbf{Absent-Option Suite (1,200 pairs)}} & \multicolumn{4}{c}{\textbf{Insufficient-Evidence Suite (1,200 pairs)}} \\
\cmidrule(lr){2-4}\cmidrule(l){5-8}
Model & False $\downarrow$ & Forc. $\downarrow$ & Pair. $\uparrow$ & Suff $\uparrow$ & False $\downarrow$ & Forc. $\downarrow$ & Pair. $\uparrow$ \\
\midrule
elephant-1 & 30.92 & 29.75 & 41.17 & 51.08 & 19.50 & 21.42 & 37.58 \\
StartLux & 1.58 & 84.58 & 14.25 & 55.00 & 7.67 & 10.50 & \underline{45.33} \\
KnowLine & 0.75 & 88.17 & 11.25 & 53.25 & 5.25 & 42.58 & 33.58 \\
d3-flash & 12.75 & 45.58 & \underline{43.33} & 60.33 & 5.75 & 49.58 & 32.00 \\
OneJev & 4.75 & 82.83 & 13.75 & 44.08 & 4.58 & 59.25 & 16.92 \\
Clef-Flash & 0.25 & 90.33 & 9.67 & 44.00 & 3.25 & 72.75 & 11.00 \\
Kev & 32.33 & 51.50 & 17.83 & 33.17 & 23.75 & 54.50 & 13.83 \\
Open-Jev-9B & 2.17 & 95.08 & 3.25 & 33.25 & 26.50 & 56.58 & 14.33 \\
Qwen3.5-9B & 33.25 & 65.17 & 3.75 & 33.25 & 22.17 & 70.00 & 6.33 \\
\midrule
\textbf{Shield-Jev-1.0-9B} & 26.42 & 13.50 & \textbf{61.58} & 83.42 & 4.92 & 10.08 & \textbf{75.00} \\
\midrule
mammoth-1 (27B) & 4.67 & 26.17 & 69.83 & 79.08 & 7.92 & 22.50 & 59.17 \\
\textbf{Shield-Jev-1.0-27B} & 4.33 & 8.67 & \textbf{87.67} & 88.33 & 3.17 & 17.17 & \textbf{72.42} \\
\bottomrule
\end{tabularx}
\par\smallskip
\begin{minipage}{\linewidth}
\fontsize{7.8}{9.4}\selectfont
False: false abstention on answerable views; Forc.: forced guessing on unanswerable views; Suff: accuracy on sufficient views; Pair.: paired success. Diagnostic columns are left unbolded.
\end{minipage}
\end{table}

\section{Decision Formats and Qualitative Case Studies}
\label{app:task-examples}

\subsection{Unified Decision Format Specification}

\tabref{tab:decision-examples} illustrates the five standardized decision formats supported by Shield-Jev's single-pass interface on a compact ledger example with an opening balance of 100, a credit of 30, a debit of 20, and a final balance of 110. Targets follow the order of the listed candidates; Score levels are mutually exclusive ordered intervals, whereas Multi-Choice candidates can overlap or yield an empty set $\varnothing$ without an extra abstention option.

\begin{table}[htbp]
\centering
\caption{Standardized decision formats illustrated on a compact synthetic ledger case.}
\label{tab:decision-examples}
\small
\arrayrulecolor{ReportRule}
\begin{tabularx}{\linewidth}{@{}p{.17\linewidth}Xp{.33\linewidth}p{.15\linewidth}@{}}
\toprule
\textbf{Format} & \textbf{Question} & \textbf{Candidates} & \textbf{Target} \\
\midrule
Choice & What is the final balance? & 100; 110; 120 & $(0,1,0)$ \\
Noul & Is the final balance at least 100? & No; Yes & $(0,1)$ \\
Score & Which interval contains the final balance? & $[0,100)$; $[100,120)$; $[120,\infty)$ & $(0,1,0)$ \\
Multi-Choice & Which statements hold? & $\ge 100$; $< 120$; $> 120$ & $(1,1,0)$ \\
Abstention (pres./miss.) & What is the final balance? & 100; 110 (or 130); 120; None of these & $(0,1,0,0)$ / $(0,0,0,1)$ \\
\bottomrule
\end{tabularx}
\end{table}

\subsection{Qualitative GRC Case Studies}
\label{app:case-studies}

\begin{figure}[p]
\centering
\definecolor{CaseBorder}{HTML}{7E8794}
\definecolor{CaseRule}{HTML}{C6CDD2}
\definecolor{CaseAxis}{HTML}{555E6B}
\definecolor{CaseRed}{HTML}{C0392B}
\definecolor{CaseBlue}{HTML}{103CC8}
\definecolor{PillGBorder}{HTML}{4A74A5}
\definecolor{PillGFill}{HTML}{F2F7FC}
\definecolor{PillRBorder}{HTML}{3D7A5A}
\definecolor{PillRFill}{HTML}{F1F8F4}
\definecolor{PillCBorder}{HTML}{6E5494}
\definecolor{PillCFill}{HTML}{F6F3FA}
\definecolor{PillMBorder}{HTML}{A67C2E}
\definecolor{PillMFill}{HTML}{FDF8EE}
\newcommand{\CasePill}[3]{%
  \begingroup\setlength{\fboxsep}{1.6pt}\setlength{\fboxrule}{0.55pt}%
  \fcolorbox{#1}{#2}{\ttfamily\fontsize{7.4}{8.6}\selectfont\color{ReportInk}#3}%
  \endgroup}
\newcommand{\CaseSubhead}[1]{\par\vspace{3.5pt}{\sffamily\bfseries\fontsize{7.8}{9.2}\selectfont\color{ReportInk}#1}\par\vspace{1.5pt}}
\newcommand{\CaseProbAxis}[4]{%
  \noindent\begin{tikzpicture}[x=\dimexpr\linewidth-6pt\relax, y=1pt]
    \draw[CaseAxis, line width=0.55pt] (0,0) -- (1,0);
    \draw[CaseAxis, line width=0.55pt] (0,-2.5) -- (0,2.5);
    \draw[CaseAxis, line width=0.55pt] (1,-2.5) -- (1,2.5);
    \ifnum#4=1
      \draw[CaseRule, densely dashed, line width=0.5pt] (0.5,-3.2) -- (0.5,3.2);
    \fi
    \fill[CaseRed] (#1,0) circle[radius=2.2pt];
    \fill[CaseBlue] (#2,0) ++(0,2.7pt) -- ++(2.7pt,-2.7pt) -- ++(-2.7pt,-2.7pt) -- ++(-2.7pt,2.7pt) -- cycle;
    \node[anchor=north west, inner sep=0pt, font=\ttfamily\fontsize{6.6}{7.8}\selectfont, text=ReportInk] at (0,-4.6) {0\%};
    \node[anchor=north, inner sep=0pt, font=\ttfamily\fontsize{6.6}{7.8}\selectfont, text=ReportInk] at (0.5,-4.6) {#3};
    \node[anchor=north east, inner sep=0pt, font=\ttfamily\fontsize{6.6}{7.8}\selectfont, text=ReportInk] at (1,-4.6) {100\%};
  \end{tikzpicture}%
}
\tcbset{
  grccase/.style={
    enhanced,
    colback=white,
    colframe=CaseBorder,
    boxrule=0.6pt,
    arc=0pt,
    left=7pt,right=7pt,top=4.5pt,bottom=4.5pt,
    middle=3.5pt,
    segmentation style={solid, CaseRule, line width=0.5pt},
    valign=top,
    valign lower=bottom,
    fontupper=\ttfamily\fontsize{7.4}{9.0}\selectfont\color{ReportInk}\raggedright,
    fontlower=\ttfamily\fontsize{7.1}{8.5}\selectfont\color{ReportInk},
  }
}

\begin{tcbraster}[raster columns=2, raster equal height=rows, raster column skip=8pt, raster row skip=6pt, raster width=\linewidth]
\begin{tcolorbox}[grccase]
{\sffamily\bfseries\fontsize{9.2}{10.8}\selectfont\color{ReportInk}Case A:}\;\CasePill{PillGBorder}{PillGFill}{G/ASSU \textbar{} FAC-AuditFindings}
\vspace{3.5pt}{\color{CaseRule}\hrule height 0.5pt}
\CaseSubhead{Evidence excerpt (FY2024 Single Audit)}
For one of the invoices selected to verify allowability of benefits expenses charged to the grant, we reviewed an invoice for \$1,750 which was for services provided in May 2023 but coded to the grant in the current year. ... Management does not disagree and will follow established procedure to record costs in the proper period of performance and review procedures with accounting staff (CFO; target June 30, 2025).
\CaseSubhead{Question and candidates}
Select the internal-control classification of this finding:\\
(A) Material weakness\\
(B) \textbf{Significant deficiency} [gold]\\
(C) Other reported finding
\tcblower
\noindent{\color{CaseRed}elephant-1}\hfill{\color{CaseBlue}Shield-Jev-1.0-9B}\\[-0.5pt]
\noindent{\color{CaseRed}Other 77.7\% (gold 20.6\%) $\times$}\hfill{\color{CaseBlue}Sig.\ def.\ 57.1\% $\checkmark$}\\[4pt]
\CaseProbAxis{0.2059}{0.5711}{P(gold): 20.6\% $\rightarrow$ 57.1\%}{1}
\end{tcolorbox}%
\begin{tcolorbox}[grccase]
{\sffamily\bfseries\fontsize{9.2}{10.8}\selectfont\color{ReportInk}Case B:}\;\CasePill{PillRBorder}{PillRFill}{R/FINR \textbar{} FinQA}
\vspace{3.5pt}{\color{CaseRule}\hrule height 0.5pt}
\CaseSubhead{Evidence excerpt (Aon Corp.\ 2007 10-K, \$M)}
2005 restructuring plan liabilities:\\
Balance at Dec 31, 2005 \dotfill\ 116\\
Expensed in 2006 \dotfill\ 155\\
Cash payments in 2006 \dotfill\ -141\\
Foreign currency revaluation \dotfill\ 4\\
Balance at Dec 31, 2006 \dotfill\ 134\\
... Balance at Dec 31, 2007 \dotfill\ 63
\CaseSubhead{Question and candidates}
What is the net change in Aon's unpaid restructuring liabilities during 2006?\\
(A) 21.6 \hfill (B) 19.8 \hfill (C) 16.2 \hfill (D) \textbf{18.0} [gold]
\tcblower
\noindent{\color{CaseRed}elephant-1}\hfill{\color{CaseBlue}Shield-Jev-1.0-9B}\\[-0.5pt]
\noindent{\color{CaseRed}21.6: 73.9\% (gold 0.5\%) $\times$}\hfill{\color{CaseBlue}18.0: 99.7\% $\checkmark$}\\[4pt]
\CaseProbAxis{0.0050}{0.9973}{P(gold): 0.5\% $\rightarrow$ 99.7\%}{1}
\end{tcolorbox}%
\begin{tcolorbox}[grccase]
{\sffamily\bfseries\fontsize{9.2}{10.8}\selectfont\color{ReportInk}Case C:}\;\CasePill{PillCBorder}{PillCFill}{C/CONT \textbar{} MAUD (Zero-Shot)}
\vspace{3.5pt}{\color{CaseRule}\hrule height 0.5pt}
\CaseSubhead{Evidence excerpt (Merger Agreement Sec.\ 5.2(a))}
... during the Interim Period, the Company shall and shall cause the Company Subsidiaries to: (A) ensure that it conducts its and their respective businesses in the ordinary course in all material respects and in compliance ... with all applicable Laws; (B) use commercially reasonable efforts to preserve intact its ... business organizations and goodwill; and (C) maintain appropriate insurance policies.
\CaseSubhead{Question and candidates}
Ordinary course efforts standard:\\
(A) Commercially reasonable efforts\\
(B) \textbf{Flat covenant (no efforts standard)} [gold]\\
(C) Reasonable best efforts
\tcblower
\noindent{\color{CaseRed}elephant-1}\hfill{\color{CaseBlue}Shield-Jev-1.0-9B}\\[-0.5pt]
\noindent{\color{CaseRed}Comm.\ reas.\ 75.3\% $\times$}\hfill{\color{CaseBlue}Flat cov.\ 57.4\% $\checkmark$}\\[3.5pt]
\CaseProbAxis{0.2457}{0.5738}{Gold (Flat cov.): 24.6\% $\rightarrow$ 57.4\%}{1}\\[3pt]
\CaseProbAxis{0.7530}{0.4247}{Trap (Comm.\ reas.): 75.3\% $\rightarrow$ 42.5\%}{1}
\end{tcolorbox}%
\begin{tcolorbox}[grccase]
{\sffamily\bfseries\fontsize{9.2}{10.8}\selectfont\color{ReportInk}Case D:}\;\CasePill{PillMBorder}{PillMFill}{G/ASSU \textbar{} Multi-Select (K=13)}
\vspace{3.5pt}{\color{CaseRule}\hrule height 0.5pt}
\CaseSubhead{Evidence excerpt (FY2023 Single Audit)}
The Housing Authority has developed cost allocation plans in which a percentage of payroll and benefit expenses are charged to the federal program ... The Housing Authority did not have controls in place to verify that costs allocated were updated for changes in hours worked for individual programs and could not provide adequate support for payroll expense allocation.
\CaseSubhead{Question and gold subset (2 of 13 obligations)}
Identify all applicable compliance categories:\\
\textbf{[1] Activities allowed or unallowed} [gold]\\
\textbf{[2] Allowable costs/cost principles} [gold]\\
{[6]} Matching, level of effort ... [distractor]\\
\textit{+ 10 other federal compliance categories (all neg.)}
\tcblower
\noindent{\color{CaseRed}elephant-1 (13$\times$ Noul)}\hfill{\color{CaseBlue}Shield-Jev-1.0-9B (1$\times$ pass)}\\[-0.5pt]
\noindent{\color{CaseRed}1/2 gold, 1 FP $\times$}\hfill{\color{CaseBlue}exact 2/2, 0 FP $\checkmark$}\\[3.5pt]
\CaseProbAxis{0.0890}{0.9670}{Gold \#1 (Allowed): 8.9\% $\rightarrow$ 96.7\%}{1}\\[3pt]
\CaseProbAxis{0.8740}{0.0340}{Trap \#6 (Effort): 87.4\% $\rightarrow$ 3.4\%}{1}
\end{tcolorbox}
\end{tcbraster}
\caption{Qualitative GRC cases comparing elephant-1 (red circles) and Shield-Jev-1.0-9B (blue diamonds). Cases A--B plot $P(\text{gold})$ on single-label tasks; Cases C--D plot gold and distractor probabilities on zero-shot and multi-select tasks.}
\Description{Four held-out GRC case cards comparing elephant-1 and Shield-Jev-1.0-9B probability outputs across single-label and 13-option multi-select tasks.}\label{fig:qualitative-grc-cases}
\end{figure}
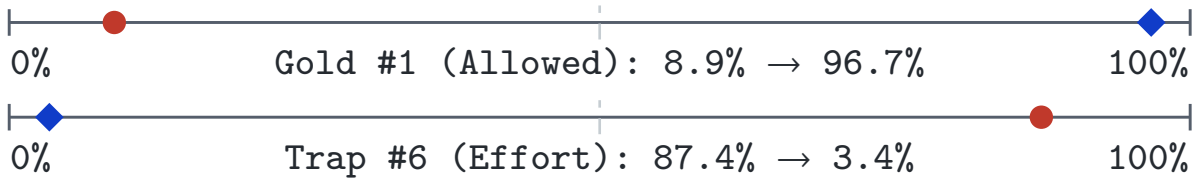

\figref{fig:qualitative-grc-cases} presents four held-out cases spanning all three GRC pillars and both single-label and single-pass multi-select formats: federal audit internal control severity, financial statement liability calculation, merger agreement clause scoping, and a 13-option compliance checklist. Across the three single-label cases, unadapted elephant-1 commits high-confidence errors, and on the 13-option checklist it requires 13 binary passes while missing a true obligation and triggering a false positive. In contrast, Shield-Jev-1.0-9B returns the exact answer with calibrated probabilities in a single forward pass.

\end{document}